\documentclass[a4paper,12pt]{article}
\usepackage{amsmath}
\usepackage{amsfonts}
\usepackage{mathrsfs}
\usepackage{amssymb}
\usepackage{latexsym}
\usepackage{epsfig}
\usepackage{graphicx}
\usepackage{oldgerm}
\usepackage{bm}
\usepackage{color}
\usepackage{amstext,amsopn,amsthm}

\usepackage[hang,small,bf]{caption}
\usepackage[subrefformat=parens]{subcaption}
\usepackage{authblk}
\usepackage[hidelinks,bookmarks=false,hypertexnames=false]{hyperref}
\def\N{\mathbb{N}}
\def\C{\mathbb{C}}
\def\R{\mathbb{R}}
\def\E{\mathbb{E}}

\def\S{\mathbb{S}}

\def\x{\bm{x}}
\def\a{\bm{a}}
\def\k{\bm{k}}
\def\y{\bm{y}}

\def\u{\bm{u}}
\def\bnu{\bm{\nu}}
\def\balpha{\bm{\alpha}}
\def\n{\bm{n}}

\def\bS{\bm{S}}

\def\sM{\mathsf{M}}

\def\cM{\mathcal{M}}
\def\cF{\mathcal{F}}
\def\cR{\mathcal{R}}
\def\cD{\mathcal{D}}
\def\cS{\mathcal{S}}
\def\cI{\mathcal{I}}

\def\th{{\rm tanh}}

\def\sgn{{\rm sgn}}

\def\rN{\mathrm{N}}
\def\rBeta{\mathrm{Beta}}
\def\rGamma{\mathrm{Gamma}}
\def\rB{\mathrm{B}}
\def\rUniform{\mathrm{Uniform}}
\def\rp{\mathrm{p}}

\def\fa{\mathfrak{a}}
\def\fb{\mathfrak{b}}
\def\fc{\mathfrak{c}}

\def\bra{\langle}
\def\ket{\rangle}

\newcommand{\dblpar}[1]{\left(\! \left( #1 \right) \!\right)}

\newtheorem{thm}{Theorem}[section]
\newtheorem{lem}[thm]{Lemma}
\newtheorem{cor}[thm]{Corollary}
\newtheorem{prop}[thm]{Proposition}
\newtheorem{introdf}[thm]{Definition}
\newtheorem{introprop}[thm]{Proposition}
\newtheorem{introcor}[thm]{Corollary}

\newtheorem{df}[thm]{Definition}

\newtheorem{rem}[thm]{Remark}

\newcommand{\SSC}[1]{\section{#1}\setcounter{equation}{0}}
\newfont{\bg}{cmr10 scaled\magstep4}

\newcommand{\bigzerou}{\smash{\lower1.7ex\hbox{\bg 0}}}
\renewenvironment{description}
  {\list{}{\setlength{\labelwidth}{\dimexpr\leftmargin-\labelsep\relax}%
           \setlength{\itemindent}{0pt}%
           }}
  {\endlist}

\begin{document}

\title{\Large{\bf 
Hidden Probabilistic Structures in \\
Depth-2 Neural Networks
}}

\author[1]{Raian Suzuki\thanks{E-mail: a22.sjce@g.chuo-u.ac.jp}}

\author[1]{Saori Morimoto}

\author[1]{Makoto Katori\thanks{Corresponding author. E-mail: makoto.katori.mathphys@gmail.com}}

\affil[1]{\small Department of Physics,
%Faculty of Fundamental Science and Engineering, \newline
School of Science and Engineering,
Chuo University, \newline
Kasuga, Bunkyo-ku, Tokyo 112-8551, Japan}

\renewcommand\Authsep{\, }
\renewcommand\Authand{\, }
\renewcommand\Authands{\, }

%%%%%%%%%%%%%%%%%%%%%%%%%%%%%%%%
\date{22 December 2026}
%%%%%%%%%%%%%%%%%%%%%%%%%%%%%%%
\pagestyle{plain}
\maketitle

\begin{abstract}

We reveal hidden probabilistic structures in depth-2 neural networks with the hyperbolic tangent activation function. Inspired by the ensemble description in statistical mechanics, we represent deterministic target functions through ensemble averages of neural network outputs. The target function spaces are Gaussian-weighted $L^2$ spaces in arbitrary dimensions and the standard $L^2$ space in one dimension. We construct families of exact representations for their Gaussian-weighted Hermite and generalized Fourier bases, respectively. The hidden parameters and the output parameter are explicitly expressed as functions of finitely many independent Gaussian coordinates on a common Gaussian product probability space. Equivalent representations are obtained in terms of classical probability distributions. Numerical comparisons with independently trained neural networks support the realization of the theoretically derived probabilistic structures in actual neural network implementations.
The present results suggest that learning in depth-2 neural networks can be understood as a mechanism for selecting Wiener chaos components to reproduce a prescribed target function.

\vskip 0.2cm


%\vskip 0.2cm
%\noindent \textbf{Mathematics Subject Classification} \,
%60B20; 60H10; 60H15; 60G55

\end{abstract}
%%%%%%%%%%%%%%%%%%%%%%%%%%%%%%
%\newpage
%%%%%%%%%%%%%%%%%%%%%%%
\footnotesize 
%\tableofcontents
%%%%%%%%%%%%%%%%%%%%%%%
%\vspace{3mm}
\normalsize
%\setlength{\baselineskip}{1cm}
%\clearpage

%%%%%%%%%%%%%%%%%%%%%%%%%%%%%%%%%%%%%%%%%%%
%%% SEC1 %%%%%%%%%%%%%%%%%%%%%%%%%%%%%%%%%%%
%%%%%%%%%%%%%%%%%%%%%%%%%%%%%%%%%%%%%%%%%%
\SSC
{Introduction and Main Results}
\label{sec:introduction}
%%%%%%%%%%%%%%%%%%%%%%%%%%%%%%

Understanding the internal structure of trained neural networks is one of the fundamental challenges in the mathematical sciences of artificial intelligence. In particular, elucidating how the 
\textit{hidden and output parameters} are organized to realize learned functions is a problem of central interest in information science, data science, and statistical physics. Connections between statistical mechanics and learning have long been studied \cite{EV01,MM09,SST92,WRB93}, and considerable progress has been made in the mathematical modeling of learning processes. For example, the mean-field approach to two-layer neural networks describes the evolution of parameter distributions under stochastic gradient descent \cite{MMN18}. In the present study, we address a complementary mathematical problem: the \textit{explicit characterization of probabilistic structures} of network parameters that realize prescribed target functions.
Rather than investigating how individual network parameters evolve during learning, we construct exact representations of prescribed deterministic functions in which the hidden and output parameters are random variables. Our central objective is to elucidate the probabilistic organization of the hidden layer and its connections to the output by explicitly determining the joint probability laws and statistical dependencies of these parameters.

Our approach is motivated by a fundamental idea of \textit{statistical mechanics}: the macroscopic properties of a system consisting of many elementary constituents can be understood through the statistical organization of its microscopic states.
A classical example is provided by equilibrium statistical mechanics.
Although the microscopic dynamics of a many-particle system is governed by
deterministic equations of motion, its macroscopic thermodynamic properties
are described in terms of probability distributions of microscopic states.
For instance, the internal energy is given by the ensemble average of the
Hamiltonian with respect to a Gibbs distribution \cite{PB11,Rei16}. We
develop an analogous 
\textit{ensemble description of neural networks}, 
in which the
hidden and output parameters are regarded as 
\textit{random variables} and the target
function is represented by an \textit{expectation}.
The target function spaces considered in this paper are Gaussian-weighted $L^2$ spaces in arbitrary dimensions, treated in their unitarily equivalent form with reciprocal Gaussian weight, and the standard $L^2$ space in one dimension. We construct families of \textit{exact} probabilistic representations for the Gaussian-weighted Hermite basis functions in one dimension (Theorem~\ref{thm:main_L2}), generalized Fourier modes in one dimension (Theorem~\ref{thm:main_S'}), and Gaussian-weighted Hermite basis functions in arbitrary higher dimensions (Theorem~\ref{thm:main_L2_m}). By Hermite expansion and Fourier inversion, these representations provide reconstructions of all functions in the respective spaces in their Hilbert-space norms.

In Section~\ref{label:main}, for each 
\textit{index} $\ell\in\N$, the hidden and output parameters are explicitly given as functions of finitely many independent Gaussian random variables on a \textit{common} Gaussian product probability space. Equivalent formulations in terms of classical probability distributions, including beta, chi, and Dirichlet distributions, are also established.
The analytical basis of our constructions is 
\textit{ridgelet analysis} and, in
particular, the reconstruction framework of Sonoda and Murata \cite{SM17}.
The choice of rescaled Gaussian-weighted Hermite basis functions as \textit{admissible ridgelet functions} enables explicit evaluation of the ridgelet transforms.
For the Gaussian-weighted Hermite basis functions, the Gaussian convolution and differentiation involved
in these transforms lead to the addition of Hermite indices. 

In Section~\ref{sec:comparison}, we introduce a \textit{scale parameter} $\xi$ that preserves the exact representations (Proposition~\ref{prop:scale}) and compare theoretical relations among the network parameters with numerical data obtained from independently trained networks by fitting the scale and amplitude parameters. While our mathematical constructions are independent of any particular learning dynamics, the numerical results support the realization of the theoretically derived probabilistic structures in actual neural network implementations.

The explicit Gaussian parametrization of the network leads to a connection with the theory of \textit{Wiener chaos} \cite{Janson97,Wiener38}. Wiener introduced homogeneous chaos in connection with the mathematical foundations of statistical mechanics \cite{Wiener38}. In Section~\ref{sec:perspectives}, we investigate the Wiener chaos structure of the contributions of the hidden units to the network output. For the representations in Theorems \ref{thm:main_L2} and \ref{thm:main_L2_m}, we establish selection rules for the homogeneous chaos orders of the output parameter. These rules determine which orthogonal projections of the activation can contribute to the expectation. In particular, for the representation in Theorem \ref{thm:main_L2}, the output parameter selects a single homogeneous chaos component of the activation.
The addition of Hermite indices arising from the ridgelet transform is interpreted algebraically in terms of Wick products. For the representation in Theorem \ref{thm:main_S'}, the corresponding selection rule concerns the product of the output parameter and the renormalized activation. The distinct Wiener chaos structures associated with the three main theorems (Corollaries~\ref{cor:chaos_scalar}--\ref{cor:chaos_multi}) are summarized in Table~\ref{tab:chaos_orders}, where the allowed chaos orders are compared with the numbers of Gaussian coordinates used in the respective representations.
The present results suggest a probabilistic interpretation of learning: the hidden and output parameters are organized in such a way that appropriate Wiener chaos components are selected to reproduce a prescribed target function.

\begin{figure}[!t]
\centering
%\begin{tabular}{cc}
\includegraphics[keepaspectratio, scale=0.45]
{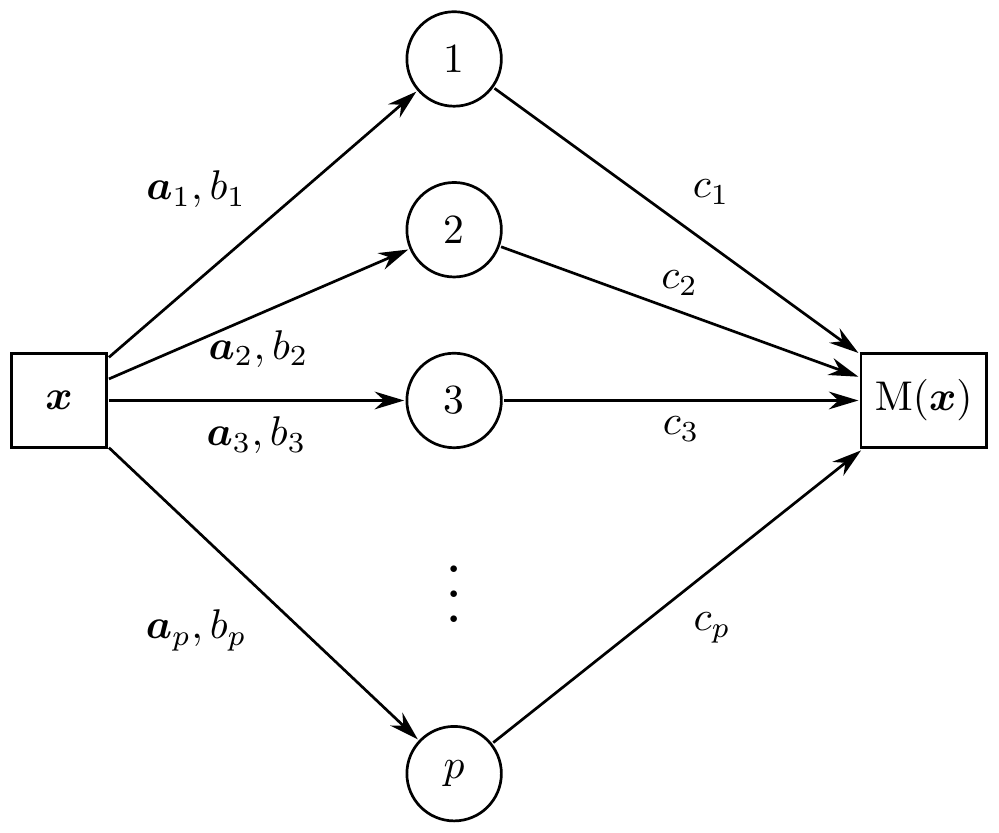}
%\end{tabular}
\caption{Schematic picture of a depth-2 
neural network \eqref{eq:machine1}. 
It has a single hidden layer with width $p$. 
}
\label{fig:NN}
\end{figure}

\begin{figure}[!t]
\begin{tabular}{cc}
\begin{minipage}[t]{0.45\hsize}
\centering
\includegraphics[keepaspectratio, scale=0.35]
{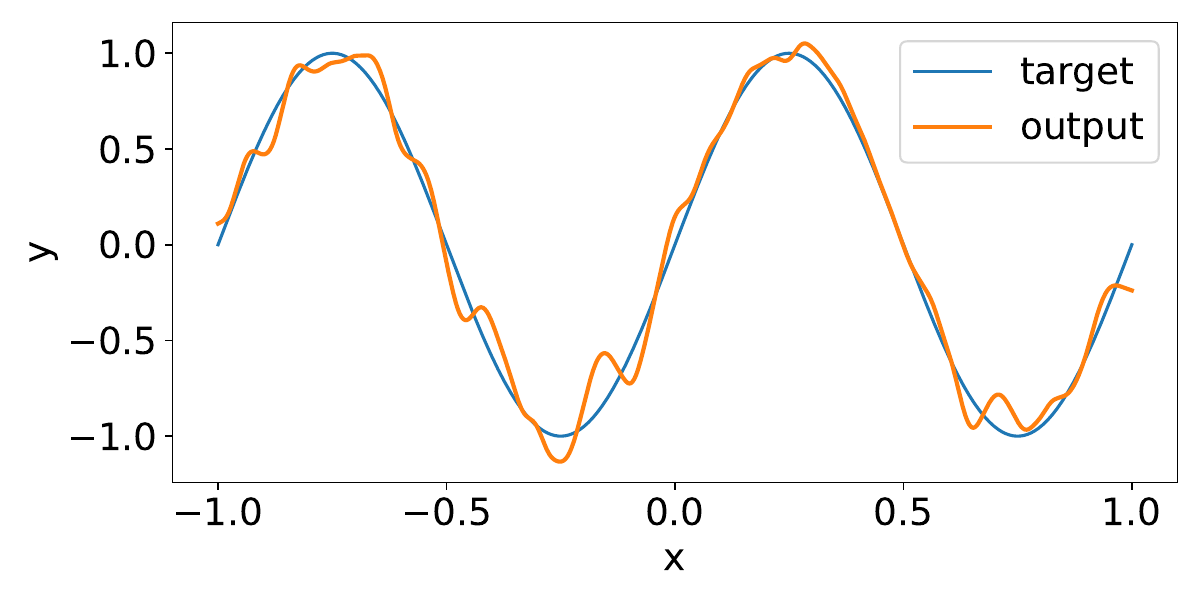}
\subcaption{
(blue) Target function $f(x)=\sin(2 \pi x)$ \\
(orange) Output $\sM(x)$ 
after 100 epochs of training}
\label{fig:simulation1_sin}
\end{minipage} &
\begin{minipage}[t]{0.45\hsize}
\centering
\includegraphics[keepaspectratio, scale=0.35]
{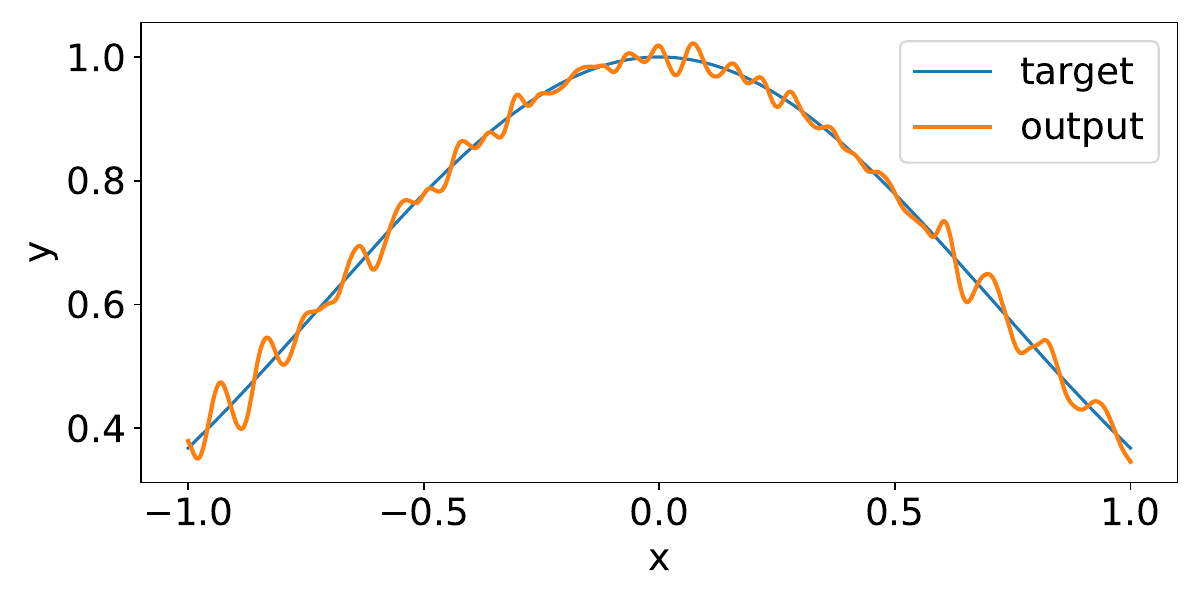}
\subcaption{
(blue) Target function $f(x)=e^{-x^2}$ \\
(orange) Output $\sM(x)$ 
after 1000 epochs of training
}
\label{fig:simulation1_Gauss}
\end{minipage} 
\end{tabular}
\caption{
Results of numerical simulation 
by the neural network
\eqref{eq:machine1} with
width $p=2 \times 10^4$.
The input domain was restricted to the interval $[-1,1]$,
and $N=100$ pairs of data,
$(x_k, f(x_k))$, $k=1,2, \dots, N$, were used.}
\label{fig:simulation1}
\end{figure}

Using the hyperbolic tangent function
\begin{equation}
\sigma(x)=\th(x), \quad x \in \R,
\label{eq:tanh}
\end{equation}
as an \textit{activation function}, 
we consider a neural network, 
\begin{align}
\sM(\x) &= \sM \Big[(\a_j, b_j, c_j)_{j=1}^p \Big](\x)
:= \sum_{j=1}^p c_j \th(\a_j \cdot \x-b_j),
\label{eq:machine1}
\end{align}
where  
$\x$ is an $m$-component vector 
$\x \in \R^m$, 
$m \in \N:=\{1,2,\dots\}$. 
Put $\N_0=\{0,1,2,\ldots\}$.
Here $p \in \N$ is the 
\textit{width} of a single hidden layer,
$(\a_j, b_j) \in \R^m \times \R$, 
$j=1,2, \dots, p$, 
are the 
\textit{hidden parameters},
and $c_j \in \C$, $j=1,2,\dots, p$ 
are the 
\textit{output parameters}, as
schematically shown by Fig.~\ref{fig:NN}. 
This is a \textit{depth-2 neural network}, with depth counted by
the two parameterized transformations, excluding the input layer.
We consider the learning of a generally complex-valued
function $f=f(\x) \in \C$ of $\x \in \R^m$, $m \in \N$
by choosing 
the set of $(m+2) p$ parameters $(\a_j, b_j, c_j)_{j=1}^p$ 
to minimize the
$\ell_2$-empirical errors,
\begin{equation}
\min_{(\a_j, b_j, c_j)_{j=1}^p}
\frac{1}{N} \sum_{k=1}^N
\Big| f(\x_k)- \sM[(\a_j, b_j, c_j)_{j=1}^p](\x_k) \Big|^2
+\Omega[(\a_j, b_j, c_j)_{j=1}^p],
\label{eq:minimum}
\end{equation}
where $N$ is the number of training samples and $\Omega$
is an appropriate regularization term.
Figure \ref{fig:simulation1} demonstrates the
learning results of the network \eqref{eq:machine1}
for functions of a single-component input ($m=1$), 
$f(x)=\sin(2 \pi x)$ and $f(x)=e^{-x^2}$.

%%%%%%%%%%%%%%%%%%%%%%%%%%%%%%%%%%%%%

%%%%%%%%%%%%%%%%%%%%%%%%%
%%%%%%%%%%%%%%%%%%%%%%%%%%%%%%%%%%%%%
%%%%%%%%%%%%%%%%%%%%%%%%%%

As an idealization of the learning problem \eqref{eq:minimum},
we consider exact representation of the target on the entire input domain,
that is, the equality
\begin{equation}
f(\x)=\sum_{j=1}^p c_j \th(\a_j \cdot \x-b_j), 
\quad \x \in \R^m,
\label{eq:equation}
\end{equation}
is sought whenever possible. This equation will be called the 
\textit{learning equation}. 

The paper is organized as follows.
The remainder of Section~\ref{sec:introduction} presents the main results, the numerical comparison, the Wiener chaos analysis, and future directions.
Section~\ref{sec:ridgelet} introduces the ensemble description and the
ridgelet reconstruction framework. Section~\ref{sec:T} gives explicit
formulas for the normalized ridgelet transforms, and
Section~\ref{sec:proofs} presents the proofs. Appendix~\ref{app:integral}
discusses the integral entering the normalization factors, and
Appendix~\ref{app:limits} treats limiting representations
in $\xi \downarrow 0$ and $\xi \to \infty$.
The principal indices and parameters are summarized in Table~\ref{tab:principal_indices}.
\begin{table}[htbp]
\centering
\caption{Principal indices and parameters used in this paper.}
\label{tab:principal_indices}
\small
\renewcommand{\arraystretch}{0.94}
\begin{tabular}{lll}
\hline
Symbol & Range & Mathematical role\\ \hline
\multicolumn{3}{l}{\textit{Input dimension}}\\
$m$ & $\N$ & Number of input components\\
\multicolumn{3}{l}{\textit{Target-function indices}}\\
$n$ & $\N_0$ & Index of the Hermite basis\\
$\n$ & $\N_0^m$ & Multi-index of the multivariate Hermite basis\\
$p$ & $\R$ & Index of the generalized Fourier basis\\
\multicolumn{3}{l}{\textit{Representation and fitting parameters}}\\
$\ell$ & $\N$ & Index of the probabilistic representations\\
$\xi$ & $(0,\infty)$ & Continuous scale parameter\\
$\tau$ & $\R$ & Amplitude parameter for numerical fitting\\
\multicolumn{3}{l}{\textit{Derived index}}\\
$\kappa(m,\ell)$ & $2\N+1$ & Index determined by $m$ and $\ell$\\
\multicolumn{3}{l}{\textit{Gaussian dimension and chaos order}}\\
$d$ & $\N$ & Dimension of the Gaussian marginal\\
$q$ & $\N_0$ & Order of homogeneous Wiener chaos\\ \hline
\end{tabular}
\end{table}

%%%%%%%%%%%%%%%%%%%%%%%%%%%%%%%%%%%
\subsection{Main theorems}
\label{label:main}
Let $\gamma=\rN(0,\tfrac12)$ be the Gaussian probability measure on $\R$ with mean zero and variance $1/2$.
We consider the \textit{infinite-dimensional Gaussian product probability space}
\begin{equation}
(\Omega,\mathcal F,\mathbb P)=(\R^{\N},\mathcal B(\R)^{\otimes\N},\gamma^{\otimes\N}).
\label{eq:space}
\end{equation}
Let $G_j(\omega)=\omega_j$ ($j\in\N$) be the coordinate random variables (see \cite{Janson97}). We denote by $\E$ the expectation with respect to $\mathbb P$.
For $d\in\N$, the \textit{coordinate projection} $\pi_d:\Omega\to\R^d$ is given by $\pi_d(\omega)=(\omega_1,\ldots,\omega_d)$. Its pushforward measure $(\pi_d)_*\mathbb P=\gamma^{\otimes d}$ is the \textit{$d$-dimensional Gaussian marginal} of $\mathbb P$.
For each $d\in\N$, define the sub-$\sigma$-algebra
$\mathcal F_d=\sigma(G_1,\ldots,G_d)=\pi_d^{-1}(\mathcal B(\R^d))$.
The increasing family $(\mathcal F_d)_{d\in\N}$ is a \textit{filtration}, and
$\mathcal F=\sigma\left(\bigcup_{d\in\N}\mathcal F_d\right)$.

For the index set $J=\{1,\ldots,d\}$, we write a partition into nonempty subsets as the disjoint union
\[
J=\bigsqcup_{s=1}^{r} J_s,
\]
and $|J_s|$ denotes the \textit{cardinality} of $J_s$.
Throughout this paper, random variables and random vectors are generally denoted by uppercase letters, and their realizations by the corresponding lowercase letters. Unless otherwise specified, probability density functions are given with respect to Lebesgue measure on the corresponding Euclidean spaces.
Let $\lfloor x\rfloor$ denote the greatest integer less than or equal to $x\in\R$ (the floor function).
The following constants are common to the three main theorems.
For $m \in \N$ and $\ell \in \N$, define
\begin{equation*}
\begin{aligned}
\kappa(m,\ell)&:=2\ell+1+2\left\lfloor\frac{m-1}{2}\right\rfloor\\
&=\begin{cases}
m+2\ell,&m\text{ is odd},\\
m+2\ell-1,&m\text{ is even}.
\end{cases}
\end{aligned}
\end{equation*}
In particular, $\kappa(1,\ell)=2\ell+1$.
For $s>0$, define
\begin{equation}
\cI_1(s):=\int_0^\infty \frac{k^s}{\sinh(\pi k/2)}e^{-k^2/4}\,dk.
\label{eq:cI1}
\end{equation}
Put
\[
K_{m,\ell}:=\frac{(-1)^{(\kappa(m,\ell)-1)/2}(2\pi)^m}{\sqrt{2^{\kappa(m,\ell)}\kappa(m,\ell)!}},\qquad
\Delta_{m,\ell}:=K_{m,\ell}\cI_1(\kappa(m,\ell)-m).
\]
Since $\kappa(m,\ell)-m>0$ and $K_{m,\ell}\ne0$, we have
\[
0<|\Delta_{m,\ell}|<\infty.
\]
Indeed, for $s>0$ the integrand defining $\cI_1(s)$ is positive, behaves as $(2/\pi)k^{s-1}$ near zero, and decays exponentially at infinity, so that $0<\cI_1(s)<\infty$.

%%%%%%%%%%%%%%%%%%%%%
\subsubsection{Gaussian-weighted Hermite basis}
\label{sec:main_L2R}
%%%%%%%%%%%%%%%%%%%%%%%%%%%%%%%
We consider the $L^2$-space on $\R$
with the Gaussian measure, 
$\mathcal H:=L^2(\R, w(x)dx)$, where
\begin{equation}
w(x)=\frac{1}{\sqrt{\pi}} e^{-x^2}
\label{eq:w}
\end{equation}
denotes the reference density with respect to
the Lebesgue measure $dx$ on $\R$.
The \textit{Hermite polynomials} 
$\{H_n(x) \}_{n \in \N_0}$ are 
defined by
\begin{equation*}
H_n(x) := \sum_{\ell=0}^{\lfloor n/2 \rfloor}
(-1)^{\ell} \frac{n!}{\ell ! (n-2 \ell)!}
(2x)^{n-2 \ell}, 
\quad x \in \R, \quad n \in \N_0, 
\end{equation*}
Let $\cD=d/dx$. Then
\textit{Rodrigues' formula} is given by
\begin{equation}
H_n(x) = (-1)^n e^{x^2} \cD^n e^{-x^2},
\quad x \in \R, \quad n \in \N_0. 
\label{eq:Hermite2}
\end{equation}
We denote by $\{h_n(x)\}_{n \in \N_0}$ 
the \textit{normalized Hermite polynomials}, 
\begin{equation}
h_n(x) :=\frac{H_n(x)}{\sqrt{2^n n!}},
\quad x \in \R, \quad n \in \N_0.
\label{eq:hn}
\end{equation}
Then $\{h_n(x)\}_{n \in \N_0}$ form 
a complete orthonormal system for $\mathcal H$,
%\begin{equation*}
$\bra h_n, h_m \ket_{\mathcal H}
=\delta_{n m}, %\quad 
n, m \in \N_0$,
%\end{equation*}
where the inner product is defined by
%\begin{equation}
$\bra f, g \ket_{\mathcal H} 
:=\int_{\R} f(x) \overline{g(x)} 
w(x) dx$, 
%\label{eq:inner}
%\end{equation}
and $\delta_{nm}$ is the Kronecker delta.
Consider the unitary map
\[
\begin{array}{rcl}
\mathcal U:\mathcal H&\longrightarrow&\widetilde{\mathcal H},\\
f&\longmapsto&fw,
\end{array}
\]
where
\[
\widetilde{\mathcal H}:=\mathcal U\mathcal H=L^2(\R,w(x)^{-1}dx).
\]
The inner product and the associated norm in $\widetilde{\mathcal H}$ are defined by
\[
\bra f,g\ket_{\widetilde{\mathcal H}}:=\int_{\R} f(x)\overline{g(x)}w(x)^{-1}dx,
\qquad
\|f\|_{\widetilde{\mathcal H}}:=\sqrt{\bra f,f\ket_{\widetilde{\mathcal H}}},
\]
respectively. The \textit{Gaussian-weighted Hermite basis functions} $h_nw$, $n, m \in\N_0$, form 
a \textit{complete orthonormal basis} of $\widetilde{\mathcal H}$, since
\[
\bra h_nw,h_{m}w\ket_{\widetilde{\mathcal H}}=\bra h_n,h_{m}\ket_{\mathcal H}=\delta_{n m}.
\]
Every function in $\widetilde{\mathcal H}$ admits an expansion in this orthonormal basis, with convergence in the norm of $\widetilde{\mathcal H}$. Thus, for each fixed $\ell\in\N$, Theorem~\ref{thm:main_L2} given below
provides a reconstruction of every element of $\widetilde{\mathcal H}$ as a norm limit of finite linear combinations of the probabilistic representations.

Let $\mathcal S(\R)$ denote the \textit{Schwartz space} of infinitely differentiable complex-valued functions $g$ on $\R$ that, 
together with all their derivatives, decay faster than any inverse power of $|x|$ as $|x|\to\infty$, that is,
\[
\sup_{x\in\R}|x^j g^{(k)}(x)|<\infty
\quad\text{for all }j,k\in\N_0, 
\]
where $g^{(k)}$ denotes the $k$th derivative of 
$g$, with $g^{(0)}=g$.
In particular, $h_n w \in \mathcal{S}(\R)$, 
$\forall n \in \N_0$.

%%%%%%%%%%%%%%%%%%%%%%%%%%%%
$\rB(\alpha, \beta)$ is the beta function
defined by
$\rB(\alpha, \beta):= 
\frac{\Gamma(\alpha) \Gamma(\beta)}{\Gamma(\alpha+\beta)}$ 
using the gamma function 
$\Gamma(\alpha):=\int_0^{\infty} u^{\alpha-1} e^{-u} du$,
$\alpha > 0$.

%%%%%%%%%%%%%%%%%%%%%%%%%%%%%%%%
\begin{thm}
\label{thm:main_L2}
Assume that the target function $f$ is one of the  orthonormal basis functions 
of $\widetilde{\mathcal H}$, that is,
\[
f(x)=h_n(x) w(x),
\quad x \in \R, 
\quad n \in \N_0.
\]
For any $\ell\in\N$, the dimension of the Gaussian marginal is
\[
d=n+\kappa(1,\ell)+1=n+2\ell+2.
\]
Partition $J=\bigsqcup_{s=1}^3 J_s$ with $|J_1|=1$, $|J_2|=n+1$, and $|J_3|=2\ell$.
For convenience, set $J_1=\{1\}$. Put
\[
U=\sqrt{\sum_{j\in J_2}G_j^2},
\qquad 
V=\sqrt{\sum_{j\in J_3}G_j^2}.
\]
Set the hidden parameters as
\[
\fa((u,v))=\frac{u}{v},\qquad \fb((u,v),g)=\frac{g}{v}\sqrt{u^2+v^2}.
\]
The output parameter function is given by
\begin{equation}
\fc(g; n, \ell)
=c(n, \ell) h_{n+\kappa(1,\ell)}(g)
\quad \mbox{with} \quad
c(n, \ell)
=- 
\frac{\rB(\frac{n+1}{2}, \ell)}{\Delta_{1,\ell}} 
\sqrt{
\tbinom{n+\kappa(1,\ell)}{n}
}.
\label{eq:c_Hermite1}
\end{equation}
Then, for any $\ell\in\N$, the following holds:
\begin{equation}
h_n(x) w(x)
=\E \Big[
\fc(G_1; n, \ell)
\tanh \big\{ \fa((U,V)) x
- \fb((U,V), G_1) \big\} \Big],
\quad x \in \R.
\label{eq:main_L2}
\end{equation}
\end{thm}
To state the following proposition, we introduce random variables with the following probability distributions.
\begin{description}
\item[\textup{(D1)}] \textit{Beta distribution.} If a random variable $\Xi_{1}$ follows the
\textit{beta distribution} with
probability density function, 
\begin{equation*}
\rp_{\Xi_{1}}(x)=\frac{1}{\rB(\alpha, \beta)} x^{\alpha-1}
(1-x)^{\beta-1},
\quad x \in [0, 1],
\end{equation*}
where $\alpha>0$ and $\beta>0$ are the shape parameters, then
we write 
$\Xi_{1} \sim \rBeta(\alpha, \beta)$.

\item[\textup{(D2)}] \textit{Beta prime distribution.} If a positive random variable $\Xi_{2}$ has the probability density function
\begin{equation*}
\rp_{\Xi_{2}}(x)=\frac{x^{\alpha-1}(1+x)^{-\alpha-\beta}}
{\rB(\alpha,\beta)},\quad x>0,
\end{equation*}
where $\alpha>0$ and $\beta>0$ are the shape parameters, then we write
$\Xi_{2}\sim\rBeta^{\prime}(\alpha,\beta)$ and call this the
\textit{beta prime distribution}.
\item[\textup{(D3)}] \textit{Chi distribution.} If a positive random variable $\Xi_{3}$ has the probability density function
\begin{equation*}
\rp_{\Xi_{3}}(x)=\frac{2^{1-k/2}}{\Gamma(k/2)}
 x^{k-1}e^{-x^2/2},\quad x>0.
\end{equation*}
where $k\in\N$, then we write $\Xi_{3}\sim\chi_k$ and call this the \textit{chi distribution} with $k$ degrees of freedom.
\item[\textup{(D4)}] \textit{Standard Gaussian vector.} A random vector $\bm Z\sim\rN_k(\bm0,I_k)$ has density
\[ (2\pi)^{-k/2}e^{-|\bm z|^2/2},\qquad \bm z\in\R^k. \]
Here $\bm0$ is the mean vector and $I_k$, the $k\times k$ identity matrix, is the covariance matrix.

\end{description}

For these distributions and their properties, see \cite{Fel68,JKB95,KBJ00}, for instance.

%%%%%%%%%%%%%%%%%%%%%%%
\begin{df}
Let $\mathcal X$ and $\mathcal Y$ be collections of random variables on $(\Omega,\mathcal F,\mathbb P)$, equipped with measurable parameter mappings $F_{\mathcal X}$ and $F_{\mathcal Y}$ from their respective joint value spaces to a common parameter space. Write
$F_{\mathcal X}(\mathcal X)=(\fa_{\mathcal X},\fb_{\mathcal X},\fc_{\mathcal X})$, %\quad
$F_{\mathcal Y}(\mathcal Y)=(\fa_{\mathcal Y},\fb_{\mathcal Y},\fc_{\mathcal Y})$.
The corresponding parameter triples are measurable with respect to the sub-$\sigma$-algebras
$\mathcal F_{\mathcal X}:=\sigma(\mathcal X)$ and
$\mathcal F_{\mathcal Y}:=\sigma(\mathcal Y)$,
respectively. We define the \textit{$(\fa,\fb,\fc)$-equivalence in law} by
\[
(\mathcal X,F_{\mathcal X})\overset{\mathrm{law}}{\equiv}(\mathcal Y,F_{\mathcal Y})
\]
if and only if
\[
(\fa_{\mathcal X},\fb_{\mathcal X},\fc_{\mathcal X})
\overset{\mathrm{law}}{=}
(\fa_{\mathcal Y},\fb_{\mathcal Y},\fc_{\mathcal Y}),
\]
where the equality is in joint distribution. When the associated parameter mappings are specified, we use the abbreviated notation
$\mathcal X\overset{\mathrm{law}}{\equiv}\mathcal Y$.
The definition also applies to vector-valued first parameters and complex-valued output parameters.
\end{df}
%%%%%%%%%%%%%%%%%%%%%%

%%%%%%%%%%%%%%%%%%%%%%%%
\begin{prop}\label{cor:main_L2}
Let $G\sim\rN(0,\tfrac12)$ be independent of the other variables in each collection. Use the normalization in Theorem \ref{thm:main_L2} and set $\fc(g;n,\ell)=c(n,\ell)h_{n+\kappa(1,\ell)}(g)$ in all cases.
\begin{description}
\item[\textup{(i)}] $\{G,X\}$: let $X>0$ with $\tanh^2 X\sim\rBeta(\tfrac{n+1}{2},\ell)$ and set
\[\fa(x)=\sinh x,\qquad \fb(x,g)=g\cosh x.\]
\item[\textup{(ii)}] $\{G,R\}$: let $R\sim\rBeta'(\tfrac{n+1}{2},\ell)$ and set
\[\fa(r)=\sqrt r,\qquad \fb(r,g)=g\sqrt{1+r}.\]
\item[\textup{(iii)}] $\{G,U,V\}$: let $U\sim\chi_{n+1}$ and $V\sim\chi_{2\ell}$ be independent and set
\[\fa((u,v))=\frac{u}{v},\qquad \fb((u,v),g)=\frac{g}{v}\sqrt{u^2+v^2}.\]
\end{description}
Then the following equivalences hold, with the Gaussian collection $\{G_j:j\in J\}$ equipped with the parameter functions 
in Theorem \ref{thm:main_L2}:
\[
\{G_j:j\in J\}\overset{\mathrm{law}}{\equiv}\{G,X\}\overset{\mathrm{law}}{\equiv}\{G,R\}\overset{\mathrm{law}}{\equiv}\{G,U,V\}.
\]
\end{prop}

%%%%%%%%%%%%%%%%%%%%%%%%%%%%
\vskip 0.3cm

%%%%%%%%%%%%%%%%%%%%%
\subsubsection{Generalized Fourier basis}
\label{sec:main_S'R}
%%%%%%%%%%%%%%%%%%%%%%%%%%%%%%%

The \textit{tempered distributions} are generalized functions that act on rapidly decreasing smooth test functions.
In particular, Dirac delta distributions are tempered distributions.
Let $\mathcal S'(\R)$ denote the space of tempered distributions.
We consider the Fourier basis of $L^2(\R,dx)$,
\begin{equation}
\phi_p(x)=\frac{1}{\sqrt{2\pi}}e^{i px},\qquad p\in\R,
\quad i :=\sqrt{-1}, 
\label{eq:phi1}
\end{equation}
in the framework of the \textit{Gel'fand triple}, 
$\mathcal S(\R)\subset L^2(\R,dx)\subset\mathcal S'(\R)$.
This framework allows us to treat basis functions that are not square integrable as tempered distributions.
The orthogonality relation for the functions in \eqref{eq:phi1},
$\int_{\R}\phi_p(x)\overline{\phi_{p'}(x)}dx=\delta(p-p')$,
is understood distributionally, 
not as an inner product on $\cS'(\R)$.
Theorem~\ref{thm:main_S'} given below
provides the exact probabilistic representation of
each Fourier mode.
For generalized Fourier basis functions 
\eqref{eq:phi1}, we introduce the 
\textit{renormalized hyperbolic tangent function}
\begin{equation*}
\tanh_{\rm ren}(y;b):=\tanh(y-b)-\tanh(-b),\qquad y,b\in\R.
\end{equation*}
By definition, $\tanh_{\rm ren}(0;b)=0$. We call this subtraction a renormalization, since it renders the probabilistic representation absolutely integrable even though the two terms are not separately integrable. Related subtraction procedures can be found in Fourier-based neural network approximation~\cite{Barron93} and in the modification of activation functions to satisfy admissibility conditions~\cite{SIIA21}.
Since
\[\tanh_{\rm ren}(y;b)=\int_0^y\frac{du}{\cosh^2(u-b)},\]
Tonelli's theorem gives
\begin{equation}\label{eq:ren_bias}
\int_{\R}|\tanh_{\rm ren}(y;b)|\,db=2|y|,\qquad y\in\R.
\end{equation}
Thus the renormalized activation is integrable with respect to the hidden parameter $b$ for each fixed $y$.
\begin{description}
\item[\textup{(D5)}] \textit{Standard Cauchy distribution.} We denote by $\Xi_{5}\sim {\rm Cauchy}(0,1)$ the standard Cauchy random variable with probability density function
\begin{equation*}
\rp_{\Xi_{5}}(x)=q(x)=\frac{1}{\pi(1+x^2)},\qquad x\in\R.
\end{equation*}
The location and scale parameters are zero and one, respectively.
\end{description}

%%%%%%%%%%%%%%%%%%%%%%%%%%%%%%%%%%%%%%
\begin{thm}
\label{thm:main_S'}
Assume that the target function $f$ is one of the generalized Fourier basis functions of $L^2(\R,dx)$, that is,
\[
f(x)=\phi_p(x),\qquad x\in\R,\quad p\in\R.
\]
For $p\ne0$ and any $\ell\in\N$, the dimension of the Gaussian marginal is
\[
d=\kappa(1,\ell)+1=2\ell+2.
\]
Partition $J=\bigsqcup_{s=1}^3 J_s$ with $|J_1|=|J_2|=1$ and $|J_3|=2\ell$. For convenience, set $J_1=\{1\}$ and $J_2=\{2\}$. Put
\[
U=\frac{G_1}{G_2},\qquad 
Z=\frac{1}{p^2} \sum_{j\in J_3}G_j^2.
\]
Set
\begin{align}
&\fa(z) =\frac{1}{2\sqrt z}, \qquad
\fb(z,u)=\frac{u}{2\sqrt z}, 
\label{eq:FourierB1}
\\
&\fc(u;p,\ell) =c(p,\ell)\frac{\phi_p(u)}{q(u)}
\quad \mbox{with} \quad
c(p,\ell)=\frac{1}{\Delta_{1,\ell}}
\frac{ip(-1)^\ell 2^\ell\Gamma(\ell)}{\sqrt{2\kappa(1,\ell)!}},
\label{eq:FourierB2}
\end{align}
where $q$ is given in {\rm \bf{(D5)}}. 
Then, for $p\ne0$, the following holds for any $\ell\in\N$:
\begin{align}
\phi_p(x)-\phi_p(0)&=\E\Big[\fc(U;p,\ell)
\tanh_{\rm ren}\big(\fa(Z)x;
\fb(Z,U)\big)\Big].
\label{eq:main_S'}
\end{align}
For $p=0$, the target is the constant $\phi_0(x)=1/\sqrt{2\pi}$, which requires only the constant term.
\end{thm}
To state the following proposition, we introduce random variables with the following probability distributions.
\begin{description}
\item[\textup{(D6)}] \textit{Gamma distribution.} If a positive random variable $\Xi_{6}$ has the probability density function
\begin{equation*}
\rp_{\Xi_{6}}(x)=\frac{\lambda^k}{\Gamma(k)}x^{k-1}e^{-\lambda x},\qquad x>0,
\end{equation*}
where $k>0$ is the shape parameter and $\lambda>0$ is the rate parameter, we write $\Xi_{6}\sim\rGamma(k,\lambda)$.
The corresponding scale parameter is $1/\lambda$.
\item[\textup{(D7)}] \textit{Nakagami-$m$ distribution.} If $\Xi_{6}\sim\rGamma(k,\lambda)$, then $\Xi_{7}=\sqrt{\Xi_{6}}$ has the Nakagami-$m$ distribution ${\rm NK}(k,\omega)$ with $\omega=k/\lambda$, and probability density function
\[
\rp_{\Xi_{7}}(x)=\frac{2(k/\omega)^k}{\Gamma(k)}x^{2k-1}e^{-kx^2/\omega},\qquad x>0.
\]
Here $k>0$ is the shape parameter and $\omega=\E[\Xi_{7}^2]>0$ is the spread parameter.
The usual Nakagami shape restriction is $k\geq 1/2$; in our application $k=\ell\in\N$.
\item[\textup{(D8)}] \textit{Inverse Nakagami-$m$ distribution.} The reciprocal $\Xi_{8}=1/\Xi_{7}$ follows the distribution ${\rm INK}(k,\omega)$ \cite{LRN18}, with probability density function
\[
\rp_{\Xi_{8}}(x)=\frac{2(k/\omega)^k}{\Gamma(k)}x^{-2k-1}e^{-k/(\omega x^2)},\qquad x>0.
\]
The Nakagami-$m$ distribution was studied by 
Nakagami~\cite{Nakagami60} in the context of radio wave propagation, and its inverse distribution was introduced by Louzada et al.~\cite{LRN18}.
\end{description}

%%%%%%%%%%%%%%%%%%%%%%%%%%%%%%%%
\begin{prop}\label{cor:main_S'}
For $p\ne0$, let $U\sim{\rm Cauchy}(0,1)$ be independent of the other variable in each collection. Use the output parameter function $\fc(u; p, \ell)$ in Theorem \ref{thm:main_S'}.
\begin{description}
\item[\textup{(i)}] $\{Z,U\}$: let $Z\sim\rGamma(\ell,p^2)$ and set the hidden parameter functions as
\eqref{eq:FourierB1}.
\item[\textup{(ii)}] $\{Y,U\}$: let $Y\sim{\rm INK}(\ell,\tfrac{\ell}{p^2})$, and set
$\displaystyle{\fa(y)=\frac{y}{2}, \fb(y,u)=\frac{yu}{2}}$. 
\item[\textup{(iii)}] $\{V,U\}$: let $V\sim\chi_{2\ell}$, and set
$\displaystyle{\fa(v;p)=\frac{|p|}{\sqrt{2}v}, \fb(v,u;p)=\frac{|p|u}{\sqrt{2}v}}$. 
\end{description}
Then the following equivalences hold, with the Gaussian collection $\{G_j:j\in J\}$ equipped with the parameter functions 
in Theorem \ref{thm:main_S'}:
\[
\{G_j:j\in J\}\overset{\mathrm{law}}{\equiv}\{Z,U\}\overset{\mathrm{law}}{\equiv}\{Y,U\}\overset{\mathrm{law}}{\equiv}\{V,U\}.
\]
\end{prop}

The output parameter $\fc(u; p, \ell)$ 
alone is not integrable for $p\ne0$. Its expected
absolute value equals
\[
\mathbb E[|\mathfrak c(U; p, \ell)|]
=|c(p,\ell)|\int_{\mathbb R}
\frac{|\phi_p(u)|}{q(u)}q(u)\,du
=|c(p,\ell)|\int_{\mathbb R}|\phi_p(u)|\,du 
=\infty
\]
since $|\phi_p(u)|=1/\sqrt{2 \pi}$. 
It therefore belongs to neither $L^1$ nor $L^2$ of the probability space,
although its product with the renormalized activation is integrable.
The Cauchy density is not essential.
Any probability density positive
almost everywhere can replace $q$, 
with the corresponding inverse-density
weight in the output parameter function. 

%%%%%%%%%%%%%%%%%%%%%%%%%
\vskip 0.3cm

%%%%%%%%%%%%%%%%%%%%%
\subsubsection{Multivariate Gaussian-weighted Hermite basis}
\label{sec:main_L2Rm}
%%%%%%%%%%%%%%%%%%%%%%%%%%%%%%%

For general $m \in \N$ dimensions, 
we consider the $L^2$-space on $\R^m$
with the Gaussian measure, 
$\mathcal H^{(m)}:=L^2(\R^m, w(\x)d \x)$, where 
$\x=(x_1, \dots, x_m) \in \R^m$ and
\begin{equation*}
w(\x) :=\prod_{j=1}^m w(x_j) =\frac{1}{\pi^{m/2}} e^{-|\x|^2}
\end{equation*}
denotes the reference density with respect to
the Lebesgue measure 
$d \x:=\prod_{j=1}^m dx_j$ on $\R^m$.
We define the \textit{tensor-product orthonormal 
Hermite polynomials} by
\begin{equation*}
h_{\n}(\x):=
\prod_{j=1}^m h_{n_j}(x_j),
\quad \x \in \R^m, 
\quad \n=(n_1, \dots, n_m) \in \N_0^m.
\end{equation*}
They provide a complete orthonormal system for $\mathcal H^{(m)}$.
Consider the unitary map
\[
\begin{array}{rcl}
\mathcal U^{(m)}:\mathcal H^{(m)}&\longrightarrow&\widetilde{\mathcal H}^{(m)},\\
f&\longmapsto&fw,
\end{array}
\]
where
\[
\widetilde{\mathcal H}^{(m)}:=\mathcal U^{(m)}\mathcal H^{(m)}=L^2(\R^m,w(\x)^{-1}d\x).
\]
For $m=1$, these spaces and the map reduce to $\mathcal H$, $\widetilde{\mathcal H}$, and $\mathcal U$, respectively.
The inner product in $\widetilde{\mathcal H}^{(m)}$ is defined by
\[
\bra f,g\ket_{\widetilde{\mathcal H}^{(m)}}:=\int_{\R^m}f(\x)\overline{g(\x)}w(\x)^{-1}d\x,
\]
with the associated norm $\|f\|_{\widetilde{\mathcal H}^{(m)}}:=\sqrt{\bra f,f\ket_{\widetilde{\mathcal H}^{(m)}}}$. The \textit{multivariate Gaussian-weighted Hermite basis functions} $h_{\n}w$, $\n\in\N_0^m$, form an orthonormal basis of $\widetilde{\mathcal H}^{(m)}$. 
All these basis functions belong to the Schwartz space $\mathcal S(\R^m)$.
Every function in $\widetilde{\mathcal H}^{(m)}$ admits an expansion in this orthonormal basis, with convergence in the norm of $\widetilde{\mathcal H}^{(m)}$. Thus, for each fixed $\ell\in\N$, Theorem~\ref{thm:main_L2_m} given below
provides a reconstruction of every element of $\widetilde{\mathcal H}^{(m)}$ as a norm limit of finite linear combinations of exact probabilistic representations.
For $\n=(n_1, \dots, n_m) \in \N_0^m$,
we denote $|\n|:=\sum_{j=1}^m n_j$. 
We define the multinomial coefficients as
\begin{equation*}
\binom{\mu}{n_1, n_2, \ldots, n_m}:=
\begin{cases}
\displaystyle{
\frac{\mu!}{n_1! n_2! \cdots n_m!}
}, & \qquad \mbox{if $|\n|=\mu$},
\\
0, & \qquad \mbox{otherwise}.
\end{cases}
\end{equation*}

Let $\S^{m-1}$ be the unit sphere in $\R^{m}$
with the area
$\Omega_{m-1}=\frac{2 \pi^{m/2}}{\Gamma(m/2)}$.

%%%%%%%%%%%%%%%%%%%%%%%%%
\begin{thm}
\label{thm:main_L2_m}
Assume that the target function $f$ is one of the orthonormal basis functions 
of $\widetilde{\mathcal H}^{(m)}$, 
that is,
\[
f(\x)=h_{\n}(\x)w(\x),\quad \x\in\R^m,\quad \n\in\N_0^m.
\]
For any $\ell\in\N$, consider the following two Gaussian constructions.
\begin{description}
\item[\textup{(i)}] The dimension of the Gaussian marginal is
\[
d=|\n|+\kappa(m,\ell)+m+1.
\]
Partition $J=\bigsqcup_{s=1}^4 J_s$ with $|J_1|=1$, $|J_2|=|\n|+m$, $|J_3|=\kappa(m,\ell)-m$, and $|J_4|=m$.
Set $J_1=\{1\}$ and enumerate $J_4=\{j_1,\ldots,j_m\}$. Put
\[
U=\sqrt{\sum_{j\in J_2}G_j^2},
\quad 
V=\sqrt{\sum_{j\in J_3}G_j^2}, \quad
\bS=\frac{1}{\sqrt{\sum_{j\in J_4}G_j^2}}
(G_{j_1},\ldots,G_{j_m}).
\]
The parameter functions are
\begin{align}
\bm{\fa}((u,v),\bm s)&=\frac{u}{v}\bm s,\qquad \fb((u,v),g)=\frac{g}{v}\sqrt{u^2+v^2},
\nonumber\\
\fc(g,\bm s;\n,m,\ell)&=c(\n,m,\ell)h_{|\n|+\kappa(m,\ell)}(g)\prod_{j=1}^m s_j^{n_j}.
\label{eq:c_Hermite2}
\end{align}
\item[\textup{(ii)}] The dimension of the Gaussian marginal is
\[
d=|\n|+\kappa(m,\ell)+1.
\]
Partition $J=\bigsqcup_{s=0}^{m+1}J_s$ with $|J_0|=\kappa(m,\ell)-m$, $|J_s|=n_s+1$ $(1\le s\le m)$, and $|J_{m+1}|=1$.
Set $J_{m+1}=\{1\}$, choose $j_s\in J_s$ $(1\le s\le m)$, and put
\[
U_s=\sqrt{\sum_{j\in J_s}G_j^2} \quad (0\le s\le m),
\qquad \varepsilon_s=\operatorname{sgn}G_{j_s}
\quad (1\le s\le m).
\]
With $\bm U=(U_0,\ldots,U_m)$ and $\bm\varepsilon=(\varepsilon_1,\ldots,\varepsilon_m)$, set
\begin{align}
\bm{\fa}(\bm u,\bm e)&=\frac{1}{u_0}(e_j u_j)_{j=1}^m,\qquad \fb(\bm u,g)=\frac{g}{u_0}\sqrt{\sum_{j=0}^m u_j^2},
\nonumber\\
\fc(g,\bm e;\n,m,\ell)&=\widetilde c(\n,m,\ell)h_{|\n|+\kappa(m,\ell)}(g)\prod_{j=1}^m e_j^{n_j}.
\label{eq:c_Hermite3}
\end{align}
\end{description}
Here
\begin{align}
c(\n, m, \ell)
&=-\frac{1}{\Delta_{m,\ell}}\frac{\Omega_{m-1}}{2}
\rB\left(\tfrac{|\n|+m}{2},\tfrac{\kappa(m,\ell)-m}{2}\right)
\sqrt{
\tbinom{|\n|+\kappa(m,\ell)}{n_1, \ldots, n_m, \kappa(m,\ell)}
},
\nonumber\\
\widetilde c(\n,m,\ell) &=D(\n)c(\n,m,\ell)
\label{eq:consts}
\end{align}
with
\begin{equation*}
D(\n)=\frac{\Gamma(m/2)}{\Gamma((|\n|+m)/2)}
\prod_{j=1}^m\frac{\Gamma((n_j+1)/2)}{\Gamma(1/2)}.
\end{equation*}
Then, for any $\ell\in\N$, both constructions give 
\begin{equation}
h_{\n}(\x)w(\x)=\E[\fc\tanh\{\bm{\fa}\cdot\x-\fb\}],\quad \x\in\R^m,
\label{eq:main_L2_m}
\end{equation}
with the parameter triples
$(\bm{\fa}, \fb, \fc)$ evaluated at the corresponding random variables:
\end{thm}
To state the following proposition, we introduce random variables with the following probability distributions.
\begin{description}
\item[\textup{(D9)}] \textit{Uniform distribution on the unit sphere.} We write $\bm{\Xi}_{9}\sim\rUniform(\S^{m-1})$ if its density with respect to surface measure is $\rp_{\bm{\Xi}_{9}}(\bm s)=1/\Omega_{m-1}$, $\bm s\in\S^{m-1}$.
\item[\textup{(D10)}] \textit{Dirichlet distribution.} If $\bm{\Xi}_{10}=(Q_0,Q_1,\ldots,Q_m)$ has density
on the simplex $x_j>0$, $x_0=1-\sum_{j=1}^m x_j>0$, in the independent coordinates $x_1,\ldots,x_m$,
\[
\rp_{\bm{\Xi}_{10}}(\x)=
\frac{\Gamma(\sum_{j=0}^m\gamma_j)}{\prod_{j=0}^m\Gamma(\gamma_j)}
\prod_{j=0}^m x_j^{\gamma_j-1},
\]
where $\gamma_j>0$ for $0\leq j\leq m$, we write $\bm{\Xi}_{10}\sim\mathrm{Dirichlet}(\gamma_0,\gamma_1,\ldots,\gamma_m)$.
\item[\textup{(D11)}] \textit{Multivariate beta prime distribution.} If $\bm{\Xi}_{11}$ has density on $(0,\infty)^m$
\[
\rp_{\bm{\Xi}_{11}}(\x)=
\frac{\Gamma(\sum_{j=0}^m\gamma_j)}{\prod_{j=0}^m\Gamma(\gamma_j)}
\frac{\prod_{j=1}^m x_j^{\gamma_j-1}}
{(1+\sum_{j=1}^m x_j)^{\sum_{j=0}^m\gamma_j}},
\]
For $\gamma_j>0$ ($0\leq j\leq m$), we write $\bm{\Xi}_{11}\sim\mathrm{Beta}'_m(\gamma_0;\gamma_1,\ldots,\gamma_m)$
and call this the multivariate beta prime distribution.
\item[\textup{(D12)}] \textit{Rademacher distribution.} If $\Xi_{12}$ takes the values $+1$ and $-1$ with equal probability,
we call it a Rademacher random variable, with probability mass function $\rp_{\Xi_{12}}(x)=1/2$ for $x\in\{-1,1\}$.
\item[\textup{(D13)}] \textit{Sign vector.} Let $\varepsilon_1,\ldots,\varepsilon_m$ be independent Rademacher random variables. We call
$\bm{\Xi}_{13}=\bm{\varepsilon}=(\varepsilon_1,\ldots,\varepsilon_m)$ a sign vector, with realizations $\bm e=(e_1,\ldots,e_m)\in\{-1,1\}^m$. Its probability mass function is $\rp_{\bm{\Xi}_{13}}(\bm e)=2^{-m}$ for $\bm e\in\{-1,1\}^m$.
\end{description}

For the multivariate distributions above and their properties, see \cite{KBJ00}.

%%%%%%%%%%%%%%%%%%%%%%%%%%%%%%%
\begin{df}
Let $\mathcal X$ and $\mathcal Y$ be collections of random variables equipped with measurable parameter mappings as in the preceding definition of equivalence in law with
$F_{\mathcal X}(\mathcal X)=(\bm{\fa}_{\mathcal X},\fb_{\mathcal X},\fc_{\mathcal X})$ and
$F_{\mathcal Y}(\mathcal Y)=(\bm{\fa}_{\mathcal Y},\fb_{\mathcal Y},\fc_{\mathcal Y})$.
The parameter triples are $\mathcal F_{\mathcal X}$- and $\mathcal F_{\mathcal Y}$-measurable, respectively. Assume that the weighted activations are integrable for every $\x\in\R^m$. We define the \textit{$(\bm{\fa},\fb,\fc)$-equivalence in representation} by
\[
(\mathcal X,F_{\mathcal X})\overset{\mathrm{rep}}{\equiv}(\mathcal Y,F_{\mathcal Y})
\]
if and only if
\begin{align*}
\E[\fc_{\mathcal X}\tanh(\bm{\fa}_{\mathcal X}\cdot\x-\fb_{\mathcal X})]
&=\E[\fc_{\mathcal Y}\tanh(\bm{\fa}_{\mathcal Y}\cdot\x-\fb_{\mathcal Y})]
\end{align*}
for every $\x\in\R^m$. When the associated parameter mappings are specified, we use the abbreviated notation
$\mathcal X\overset{\mathrm{rep}}{\equiv}\mathcal Y$.
\end{df}
%%%%%%%%%%%%%%%%%%%%%
Under the integrability assumption in this definition,
\[
\mathcal X\overset{\mathrm{law}}{\equiv}\mathcal Y
\quad\Longrightarrow\quad
\mathcal X\overset{\mathrm{rep}}{\equiv}\mathcal Y.
\]
The converse does not hold in general. Thus equivalence in law is stronger than equivalence in representation.

%%%%%%%%%%%%%%%%%%%%%%%%%%%%%%%%%%
\begin{prop}\label{cor:main_L2_m}
Use the normalization constants 
\eqref{eq:consts} in Theorem \ref{thm:main_L2_m}. Let $G\sim\rN(0,\tfrac12)$. All variables or vectors listed separately in each collection are independent. 
\begin{description}
\item[\textup{(i)}] $\{G,X,\bS\}$: let $X>0$ with $\tanh^2 X\sim\rBeta(\tfrac{|\n|+m}{2},\tfrac{\kappa(m,\ell)-m}{2})$ and $\bS\sim\rUniform(\S^{m-1})$. Set
\begin{align*}
\bm{\fa}(x,\bm s)&=(\sinh x)\,\bm s,\quad \fb(x,g)=g\cosh x,\\
\fc(g,\bm s;\n,m,\ell)&=c(\n,m,\ell)h_{|\n|+\kappa(m,\ell)}(g)\prod_{j=1}^m s_j^{n_j}.
\end{align*}

\item[\textup{(ii)}] $\{G,\bm Q,\bm\varepsilon\}$:
Take $(Q_0,Q_1,\ldots,Q_m)\sim\mathrm{Dirichlet}\left(\tfrac{\kappa(m,\ell)-m}{2},\tfrac{n_1+1}{2},\ldots,\tfrac{n_m+1}{2}\right)$ and set
\begin{align*}
\bm{\fa}(\bm q,\bm e)&=\frac{1}{\sqrt{q_0}}
\Big(e_1\sqrt{q_1}, e_2\sqrt{q_2}, \dots, e_m\sqrt{q_m} \Big),
\quad
\fb(\bm q,g)=\frac{g}{\sqrt{q_0}},\\
\fc(g,\bm e;\n,m,\ell)&=\widetilde c(\n,m,\ell)\,h_{|\n|+\kappa(m,\ell)}(g)\prod_{j=1}^m e_j^{n_j}.
\end{align*}

\item[\textup{(iii)}] $\{G,\bm R,\bm\varepsilon\}$:
Take $\bm R\sim\mathrm{Beta}'_m\left(\tfrac{\kappa(m,\ell)-m}{2};\tfrac{n_1+1}{2},\ldots,\tfrac{n_m+1}{2}\right)$ and set
\begin{align*}
\bm{\fa}(\bm r,\bm e)&=
\Big(e_1\sqrt{r_1}, e_2\sqrt{r_2}, \dots, e_m\sqrt{r_m} \Big),\quad
\fb(\bm r,g)=g\sqrt{1+\sum_{j=1}^m r_j},\\
\fc(g,\bm e;\n,m,\ell)&=\widetilde c(\n,m,\ell)\,h_{|\n|+\kappa(m,\ell)}(g)\prod_{j=1}^me_j^{n_j}.
\end{align*}

\item[\textup{(iv)}] $\{G,\bm U,\bm\varepsilon\}$:
Take mutually independent random variables $U_0,U_1,\ldots,U_m$ with $U_j\sim\chi_{n_j+1}$ $(1\leq j\leq m)$ and $U_0\sim\chi_{\kappa(m,\ell)-m}$, and set
\begin{align*}
\bm{\fa}(\bm u,\bm e)&=\frac{1}{u_0}
\Big(e_1 u_1, e_2 u_2, \dots, e_m u_m \Big),\quad
\fb(\bm u,g)=\frac{g}{u_0}\sqrt{\sum_{j=0}^m u_j^2},\\
\fc(g,\bm e;\n,m,\ell)&=\widetilde c(\n,m,\ell)\,h_{|\n|+\kappa(m,\ell)}(g)\prod_{j=1}^me_j^{n_j}.
\end{align*}
\end{description}
Let $\mathcal G_{\rm sph}$ and $\mathcal G_{\rm sgn}$ denote the Gaussian collections $\{G_j:j\in J\}$ equipped with the parameter functions of \textup{(i)} and \textup{(ii)} of Theorem \ref{thm:main_L2_m}, respectively. Then
\[
\mathcal G_{\rm sph}\overset{\mathrm{law}}{\equiv}\{G,X,\bS\},
\]
\[
\mathcal G_{\rm sgn}\overset{\mathrm{law}}{\equiv}\{G,\bm Q,\bm\varepsilon\}\overset{\mathrm{law}}{\equiv}\{G,\bm R,\bm\varepsilon\}\overset{\mathrm{law}}{\equiv}\{G,\bm U,\bm\varepsilon\},
\]
and
\[
\mathcal G_{\rm sph}\overset{\mathrm{rep}}{\equiv}\mathcal G_{\rm sgn}.
\]
\end{prop}

For $m=1$, $D((n))=1$ and $\kappa(1,\ell)=2\ell+1$.
The sign variable can be eliminated by the symmetry of $G$ and the parity of
$h_{n+\kappa(1,\ell)}$ and $\tanh$, recovering Theorem \ref{thm:main_L2}. The two sign contributions agree because $h_{n+\kappa(1,\ell)}(-g)=(-1)^{n+1}h_{n+\kappa(1,\ell)}(g)$ and $\tanh$ is odd. The beta and chi parameters then reduce to $(n+1)/2,\ell$ and $n+1,2\ell$, respectively, recovering Proposition \ref{cor:main_L2}.

In this way, for every fixed $\ell\in\N$, the three main theorems provide
reconstructions on the full spaces $\widetilde{\mathcal H}^{(m)}$, $m\in\N$,
and $L^2(\R,dx)$ in their respective norms. The exact expectations are
constructed at the level of the basis functions; the extension to the full
spaces uses the corresponding Hilbert-space expansions.

%%%%%%%%%%%%%%%%%%%%%%%%%%%%
\subsection{Ensemble sampling and comparison with direct simulations}
\label{sec:comparison}

To compare the probabilistic representations established in Section 1.1 with parameter data obtained from numerical implementations, we introduce a \textit{scale parameter} $\xi>0$. For $s>0$, extend the definition 
\eqref{eq:cI1} of $\cI_1(s)$ to
\begin{equation*}
\cI_\xi(s):=\int_0^\infty \frac{k^s}{\sinh(\pi k/2)}e^{-k^2/(4\xi^2)}\,dk.
\end{equation*}
As at scale one, the integrand is positive, behaves as $(2/\pi)k^{s-1}$ near zero, and decays exponentially at infinity. Hence $0<\cI_\xi(s)<\infty$. Define
\begin{equation*}
\Delta_{m,\ell,\xi}:=K_{m,\ell}\xi^{-\kappa(m,\ell)-1}\cI_\xi(\kappa(m,\ell)-m).
\end{equation*}
Then $0<|\Delta_{m,\ell,\xi}|<\infty$ and $\Delta_{m,\ell,1}=\Delta_{m,\ell}$.

%%%%%%%%%%%%%%%%%%%%%
\begin{prop}\label{prop:scale}
For each fixed index $\ell$ and each $\xi>0$, all the representations of Section 1.1 remain exact after replacing their parameter functions by
\[
\fa_\xi=\xi^{-1}\fa,\quad \fb_\xi=\xi^{-1}\fb,\quad
\fc_\xi=\frac{\Delta_{m,\ell}}{\xi^{m+1}\Delta_{m,\ell,\xi}}\fc.
\]
The first equality is vector-valued in the multi-component case.
In the Fourier case, the constant term $\phi_p(0)$ is left unchanged.
\end{prop}
%%%%%%%%%%%%%%%%%%%%%%%%%
The calculations in Section 4 
with general scale $\xi >0$ establish this proposition.
Thus, even for a fixed target basis function, the index 
$\ell\in\mathbb N$ and the scale parameter $\xi>0$ can be chosen freely. This reveals a 
\textit{redundancy} in the probabilistic structures of the network parameters realizing the same target function.

We propose to perform independent learning realizations with a fixed width
$p$ of hidden layer (e.g., $p=200$), and to collect the hidden parameters and output parameters 
of accurately trained networks. 
Ensemble averaging has been studied in
connection with prediction errors and variance reduction \cite{NIH97}.
Statistical mechanical studies of ensemble learning have also examined
regularization and generalization performance \cite{KS97}.
Our purpose is instead to investigate the probabilistic structures of
learned parameters through ensemble sampling.
The statistical and geometrical structures of solution spaces in neural
networks have also been investigated from the viewpoint of statistical
mechanics \cite{BMZ19,BPZ20}. Unlike the
infinite-width limit \cite{SS20}, we let the number of learning
realizations tend to infinity at fixed width $p$. We assume that the retained
realizations are independent and identically distributed under the same
training and acceptance protocol. We consider real-valued targets
with the ordinary hyperbolic tangent activation.

Repeated training and comparison of learned parameters with ridgelet spectra were employed in \cite{SIIA21, SIIH19}. Our ensemble sampling is formulated in terms of the pooled empirical signed measure $\mu_{p,R}$ in Section \ref{sec:ridgelet}; its convergence at fixed width is established in Theorem \ref{thm:ensemble}.

%%%%%%%%%%%%%%%%%%%%%%%%%%%%%%%%%%%%%
\begin{figure}[htbp]
\captionsetup[subfigure]{justification=raggedright,singlelinecheck=false}
\begin{tabular}{cc}
\begin{minipage}[t]{0.47\hsize}
\centering
\includegraphics[keepaspectratio, scale=0.40]
{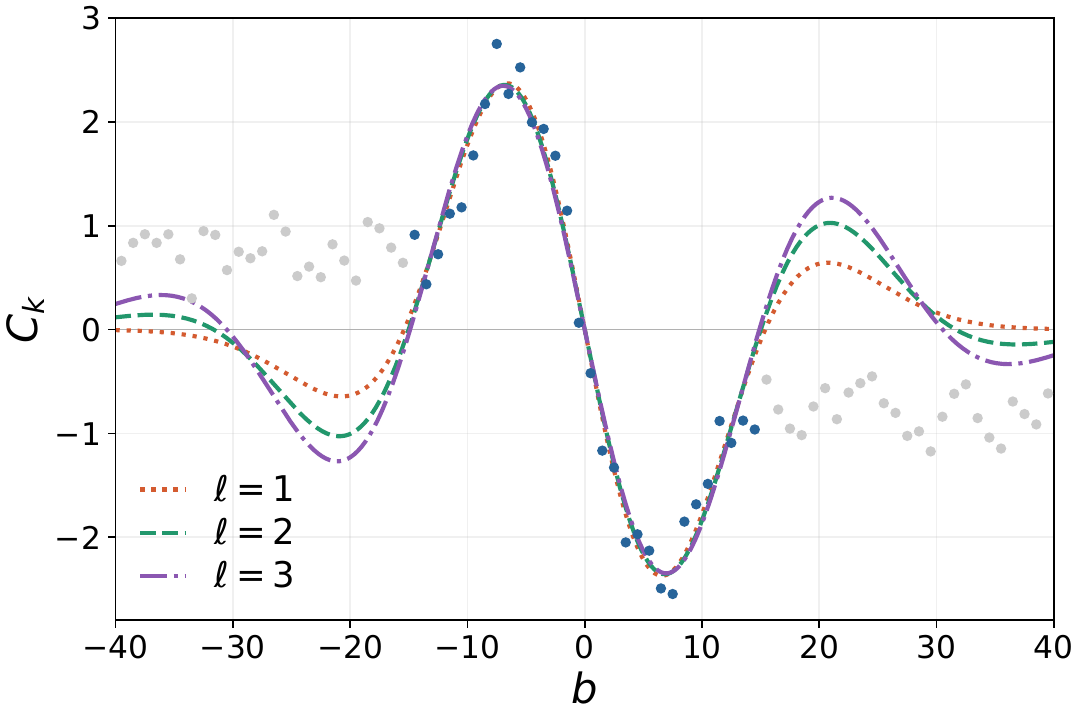}
\subcaption{Target $f(x)=h_0(x)w(x)$. Fitted triples $(\ell,\xi,\tau)$: $(1,0.131,7.46)$, $(2,0.0830,-7.91)$, $(3,0.0656,8.31)$.}
\label{fig:hit_h0}
\end{minipage} 
&
\begin{minipage}[t]{0.47\hsize}
\centering
\includegraphics[keepaspectratio, scale=0.40]
{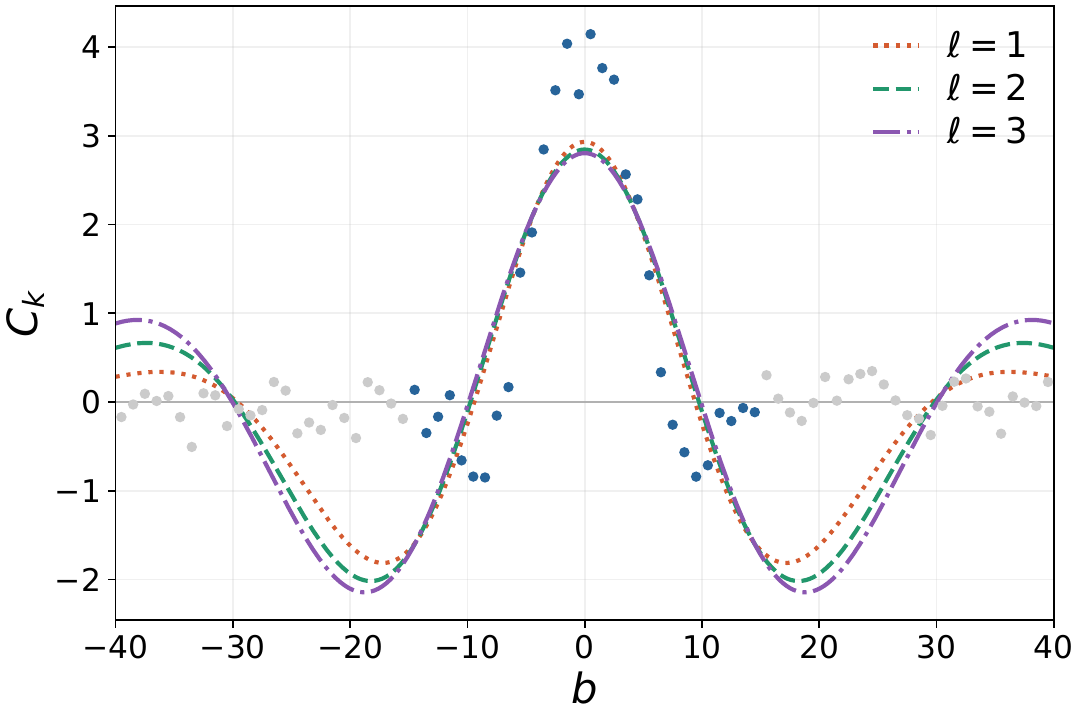}
\subcaption{Target $f(x)=h_1(x)w(x)$. Fitted triples $(\ell,\xi,\tau)$: $(1,0.0672,8.48)$, $(2,0.0501,-9.02)$, $(3,0.0417,9.50)$.}
\label{fig:hit_h1}
\end{minipage} 
\end{tabular}
\caption{Comparison of binned output-parameter sums $C_k$ with fitted curves for $p=200$ and $R=1.0\times10^{4}$ for each target. Data with $a_j^{(r)}\in[9,11]$ are selected and plotted against bin midpoints $b_k$. The curves are $\mathcal C_{n,\ell,\xi,\tau}(10,b)$ in \eqref{eq:ensemble_hermite}. For each $\ell$, the scale parameter $\xi$ and the amplitude parameter $\tau$ are fitted using bins of width $\delta b=1$ in $[-15,15]$ (blue dots). Other bins (gray dots) are shown for comparison.}
\label{fig:direct}
\end{figure}
%%%%%%%%%%%%%%%%%%%%%%%%%%

To obtain a relation for comparison with the learned parameters, consider the probabilistic representation
for the one-component target function in Theorem \ref{thm:main_L2}. 
At scale parameter $\xi=1$, its hidden parameters satisfy
\[
\fa=\frac{U}{V},\qquad \fb=\frac{G_1}{V}\sqrt{U^2+V^2}=G_1\sqrt{1+\fa^2}.
\]
By Proposition \ref{prop:scale}, $\fa=\xi\fa_\xi$ and $\fb=\xi\fb_\xi$, so that
\[
G_1=\frac{\fb}{\sqrt{1+\fa^2}}=\frac{\fb_\xi}{\sqrt{\fa_\xi^2+\xi^{-2}}}.
\]
The output parameter at scale parameter $\xi=1$ 
is $\fc=c(n,\ell)h_{n+\kappa(1,\ell)}(G_1)$. According to the third equality in Proposition \ref{prop:scale}, we set
\[
c(n,\ell,\xi):=\frac{\Delta_{1,\ell}}{\xi^2\Delta_{1,\ell,\xi}}c(n,\ell).
\]
Applying the output-parameter transformation in Proposition \ref{prop:scale} and substituting the above expression for $G_1$, we obtain the following relation for the values $(a,b,c)$ of the scaled parameter triple:
\[c=c(n,\ell,\xi)h_{n+\kappa(1,\ell)}\left(\frac{b}{\sqrt{a^2+\xi^{-2}}}\right).\]
This is a relation for individual theoretical triples. Since $G_1$ is independent of $\fa_\xi$, the conditional density of $b$ given $a$ is $\frac{1}{\sqrt{a^2+\xi^{-2}}}w(b/\sqrt{a^2+\xi^{-2}})$. In the midpoint approximation for the binned sums, the coefficient $c(n,\ell,\xi)$, the Jacobian factor, the marginal density of $a$, and the bin widths affect only the overall amplitude at fixed $a$. To compare the resulting rescaled Gaussian-weighted Hermite basis function with the data without imposing the theoretical amplitude, we introduce a free amplitude parameter $\tau\in\R$ and define the fitting function
\begin{equation}\label{eq:ensemble_hermite}
\mathcal C_{n,\ell,\xi,\tau}(a,b):=
\tau h_{n+\kappa(1,\ell)}
\left(\frac{b}{\sqrt{a^2+\xi^{-2}}}\right)
w\left(\frac{b}{\sqrt{a^2+\xi^{-2}}}\right).
\end{equation}
Here $\xi$ determines the horizontal scale, whereas $\tau$ determines the amplitude, including its sign.

%Using the oddness of $\tanh$, we replace triples $(a,b,c)$ with $a<0$ by $(-a,-b,-c)$ without changing the network output.
For each target $f(x)=h_n(x)w(x)$, $n=0$ and $1$, we collected parameters from $R=1.0\times10^{4}$ learning realizations at fixed width $p=200$. We selected triples with $a\in[9,11]$, partitioned the $b$-axis into bins $I^{(k)}$, and summed the output parameters in each bin.
%No division by the bin counts or further normalization is performed.
The sums $C_k=R\mu_{p,R}([9,11]\times I^{(k)})$ describe the coarse-grained pooled signed measure in this parameter convention.

Figure \ref{fig:direct} shows the data and fitted curves. We evaluate $\mathcal C_{n,\ell,\xi,\tau}(a,b)$ at the midpoint value $a=10$. For each fixed $\ell$, the two parameters $\xi$ and $\tau$ were fitted using bins of width $\delta b=1$ in $[-15,15]$. The resulting triples $(\ell,\xi,\tau)$ for $a=10$ are
\[
\begin{array}{ll}
n=0:&(1,0.131,7.46),\quad(2,0.0830,-7.91),\quad(3,0.0656,8.31),\\[6pt]
n=1:&(1,0.0672,8.48),\quad(2,0.0501,-9.02),\quad(3,0.0417,9.50).
\end{array}
\]
For both targets, the fitted value of $\xi$ decreases and that of $|\tau|$ increases as $\ell$ increases. Moreover, the sign of $\tau$ agrees with that of the theoretical coefficient $c(n,\ell,\xi)$ in all six cases.

We also repeated the fitting for windows $a\in[a_0-1,a_0+1]$, taking $a_0$ to be 9, 10, 11, 12, and 13. The theoretical curves were evaluated at $a=a_0$. For each prescribed $\ell$, the fitted values of $\xi$ remained nearly unchanged across these windows. This supports the robustness of the estimates with respect to the choice of the parameter window.
For each target, several fixed indices give good fits after adjustment of the scale and amplitude parameters. These results support the use of rescaled Gaussian-weighted Hermite basis functions to describe the dependence of the binned output-parameter sums on $b$, without establishing that training selects a particular probabilistic representation.

%%%%%%%%%%%%%%%%%%%%%%%%
\subsection{Wiener chaos and selection rules}
\label{sec:perspectives}
Wiener introduced homogeneous chaos in connection with the mathematical foundations of statistical mechanics \cite{Wiener38}. Here we use its algebraic and orthogonal structures to investigate the contributions of the hidden units to the network output. 
In particular, we identify the allowed Wiener chaos orders of the output parameters expressed using
the Hermite polynomials in
\eqref{eq:c_Hermite1} of Theorem \ref{thm:main_L2}
and in \eqref{eq:c_Hermite2}, \eqref{eq:c_Hermite3}
of Theorem \ref{thm:main_L2_m}, 
and of the product of the output parameter
and the renormalized activation function
expressed using the Fourier basis
in \eqref{eq:FourierB2} 
in Theorem \ref{thm:main_S'}.
These structures lead to the selection rules established below.

%%%%%%%%%%%%%%%%%%%%%%
\subsubsection{Wiener chaos decomposition and Wick products}
On the Gaussian product probability space 
\eqref{eq:space} of Section 1.1, 
let $\bm k=(k_j)_{j\ge1}$ be a finitely supported multi-index of nonnegative integers, and put
\[|\bm k|=\sum_{j\ge1}k_j,\qquad \mathsf H_{\bm k}=\prod_{j\ge1}h_{k_j}(G_j).\]
Let $\mathfrak P$ be the algebra of polynomials in finitely many Gaussian coordinates, and let
\[\mathfrak P_q=\operatorname{span}\{\mathsf H_{\bm k}:|\bm k|=q\},\qquad q\in\N_0.\]
The Hermite polynomials give the algebraic direct sum $\mathfrak P=\bigoplus_{q\ge0}\mathfrak P_q$. Define the \textit{Wick product} on $\mathfrak P$ by bilinear extension of
\[\mathsf H_{\bm k}\diamond\mathsf H_{\bm l}=\sqrt{\prod_{j\ge1}\binom{k_j+l_j}{k_j}}\,\mathsf H_{\bm k+\bm l}.\]
This product is commutative and associative, and
$\mathfrak P_{q_1}\diamond\mathfrak P_{q_2}\subseteq\mathfrak P_{q_1+q_2}$.
Thus $(\mathfrak P,\diamond)$ is a graded commutative algebra.
By independence of the Gaussian coordinates and the completeness of the normalized Hermite polynomials in $L^2(\R,w(x)dx)$, the products $\mathsf H_{\bm k}$ form a complete orthonormal system in $L^2(\Omega,\mathcal F,\mathbb P)$: finite-coordinate functions are dense in this space. Define the 
\textit{homogeneous Wiener chaos} of order $q$ by
$\mathfrak C_q:=\overline{\mathfrak P_q}^{L^2}$.
That is, $\mathfrak C_q$ is the completion of 
$\mathfrak P_q$ with respect to the $L^2$-norm and consists of all $L^2$-limits of sequences of elements 
of $\mathfrak P_q$.
The resulting orthogonal direct sum is the 
\textit{Wiener chaos decomposition} \cite{Janson97},
\begin{equation}
\label{eq:chaos_decomp}L^2(\Omega,\mathcal F,\mathbb P)=\bigoplus_{q=0}^\infty\mathfrak C_q.
\end{equation}
For $\mathsf{F}\in L^2(\Omega,\mathcal F,\mathbb P)$, the orthogonal projection onto $\mathfrak C_q$ is denoted by
\[\operatorname{Proj}_q[\mathsf{F}]=\sum_{|\bm k|=q}\E[\mathsf{F} \, \mathsf{H}_{\bm k}] \, 
\mathsf{H}_{\bm k}.
\]
All expansions converge in $L^2$. In particular,
$\mathsf{F}=\sum_{q=0}^\infty
\operatorname{Proj}_q[\mathsf{F}]$ and
$\operatorname{Proj}_0[\mathsf{F}]=\E[\mathsf{F}]$.
The leading coefficients of the Hermite polynomials show that the Wick product is the highest-order component of the ordinary product:
\[
\mathsf{F}_1\diamond \mathsf{F}_2=\operatorname{Proj}_{q_1+q_2}[\mathsf{F}_1 \, \mathsf{F}_2],\quad \mathsf{F}_i\in\mathfrak P_{q_i},\ i=1,2.
\]
By Gaussian hypercontractivity \cite{Janson97}, convergence in $L^2$ within a fixed homogeneous Wiener chaos implies convergence in $L^4$. Hence, by H\"older's inequality, the ordinary products of the polynomial approximations converge in $L^2$. The above identity therefore extends to $\mathsf{F}_i\in\mathfrak C_{q_i}$, $i=1,2$. In particular,
\begin{equation}
h_n(G_1)\diamond h_k(G_1)=\sqrt{\binom{n+k}{n}}h_{n+k}(G_1), \quad n, k \in \N_0.
\label{eq:algebra1}
\end{equation}

%%%%%%%%%%%%%%%%%%%%%%%%%%
\subsubsection{Selection rules for the probabilistic representations}\label{sec:chaos_selection}
%%%%%%%%%%%%%%%%%%%%%%%%%%%%
The construction of the probabilistic representation in Theorem \ref{thm:main_L2} is based on the 
\textit{ridgelet transform}, an integral transform to be introduced in Section 2. 
The function $\rho$ specifying its integral kernel is called a \textit{ridgelet function}. 
A key feature of our construction is the choice of a rescaled Gaussian-weighted Hermite basis function for $\rho$, 
as given in \eqref{eq:rho3}. 
It is this particular choice that gives rise to the connection with the algebraic structure of Wiener chaos described below. For the probabilistic representation of
univariate Gaussian-weighted Hermite basis 
proved by Theorem \ref{thm:main_L2}, the output parameter \eqref{eq:c_Hermite1} 
can be rewritten as
\begin{equation}
\fc=\frac{c(n,\ell)}{\sqrt{\tbinom{n+\kappa(1,\ell)}{n}}}\big(h_n(G_1)\diamond h_{\kappa(1,\ell)}(G_1)\big)
\label{eq:algebra2}
\end{equation}
by \eqref{eq:algebra1}.
The addition of the index $n$ of 
target function $f=h_n w$ 
and the index $\kappa(1, \ell)$ of ridgelet function
$\rho_{1, \ell,1}=h_{\kappa(1, \ell)} w$,
\eqref{eq:rho3} with $m=\xi=1$, found in this particular 
output parameter function
$\fc= c h_{n+\kappa(1, \ell)}$ of \eqref{eq:c_Hermite1}
is thus understood by the additivity of chaos orders under Wick multiplication \eqref{eq:algebra2}. This is an 
\textit{algebraic interpretation} of the present probabilistic representation.

For the probabilistic representations
of the multivariate Gaussian-weighted Hermite basis, write
\[
f(\x)=\E[\fc \, \Phi(\x)],\qquad \Phi(\x)=\tanh(\bm{\fa}\cdot\x-\fb).
\]
For each fixed input, $\Phi(\x)$ is bounded. If $\fc$ is square integrable, orthogonality gives
\[
f(\x)=\sum_{q=0}^\infty\E[\operatorname{Proj}_q[\fc]\operatorname{Proj}_q[\Phi(\x)]].
\]
by \eqref{eq:chaos_decomp}. Thus the chaos orders of the output parameter determine which components of the activation function contribute to the target. 
In the Fourier case we instead consider the product of the output parameter and the renormalized activation. Since this product is complex-valued, we apply the Wiener chaos decomposition to its real and imaginary parts.

%%%%%%%%%%%%%%%%%%%%%%%%%%%%
\begin{cor}\label{cor:chaos_scalar}
In the Gaussian construction of Theorem \ref{thm:main_L2} for the univariate Gaussian-weighted Hermite basis,
the output parameter satisfies
\begin{equation}
\operatorname{Proj}_q[\fc]=\begin{cases}\fc,&q=n+\kappa(1,\ell),\\0,&\text{otherwise}.
\end{cases}
\label{eq:chaos_scalar}
\end{equation}
With $\Phi(x)=\tanh(\fa x-\fb)$, we have
\[h_n(x)w(x)=\E[\fc\operatorname{Proj}_{n+\kappa(1,\ell)}[\Phi(x)]].\]
\end{cor}

%%%%%%%%%%%%%%%%%%%%%%%%%%%%%%%%
\begin{cor}\label{cor:chaos_fourier}
In the Gaussian construction of Theorem \ref{thm:main_S'} for the generalized Fourier basis with $p\ne0$,
the product $Y(x)=\fc\tanh_{\rm ren}(\fa x;\fb)$ 
is square integrable and satisfies
\[\operatorname{Proj}_{2j+1}[Y(x)]=0,\qquad j\in\N_0,\]
\[\operatorname{Proj}_0[Y(x)]=\phi_p(x)-\phi_p(0).\]
\end{cor}

%%%%%%%%%%%%%%%%%%%%%%%
\begin{cor}\label{cor:chaos_multi}
In both Gaussian constructions of Theorem \ref{thm:main_L2_m} for the multivariate basis $h_{\n} w$, 
let $\#_{\rm odd}(\n)$ denote the number of odd components of $\n$. Put
\[
q_j=|\n|+\kappa(m,\ell)+\#_{\rm odd}(\n)+2j,\qquad j\in\N_0.
\]
The output parameter is square integrable and satisfies
\[\operatorname{Proj}_q[\fc]=0,\qquad q\notin\{q_j:j\in\N_0\}.\]
With $\Phi(\x)=\tanh(\bm{\fa}\cdot\x-\fb)$, we have the absolutely convergent representation
\[
h_{\n}(\x)w(\x)=\sum_{j=0}^\infty\E[\operatorname{Proj}_{q_j}[\fc]\operatorname{Proj}_{q_j}[\Phi(\x)]],
\quad \x \in \R^m.
\]
\end{cor}

%%%%%%%%%%%%%%%%%%
Table~\ref{tab:chaos_orders} summarizes the numbers $d$ of Gaussian coordinates used in the probabilistic representations of Section 1.1 and the allowed Wiener chaos orders $q$ established in Corollaries~\ref{cor:chaos_scalar}--\ref{cor:chaos_multi}. The three main theorems exhibit distinct relationships between $d$ and $q$. The third column specifies the random variable whose Wiener chaos decomposition is considered.

%%%%%%%%%%%%%%%%%%%%%%%%%%%%
\begin{table}[!htbp]
\centering
\caption{Numbers of Gaussian coordinates and Wiener chaos selection rules.}
\label{tab:chaos_orders}
\small
\setlength{\tabcolsep}{4pt}
\begin{tabular}{l|c|cc}
\hline
Representation & $d$ & Wiener chaos & Allowed orders \\ \hline
Theorem \ref{thm:main_L2} & $n+2\ell+2$ & $\fc$ & $d-1$ \\
Theorem \ref{thm:main_S'} ($p\ne0$) & $2\ell+2$ & $Y(x)$ & $2\N_0$ \\
Theorem \ref{thm:main_L2_m} (i) & $|\n|+\kappa(m,\ell)+m+1$ & $\fc$ & $d-m-1+\#_{\rm odd}(\n)+2\N_0$ \\
Theorem \ref{thm:main_L2_m} (ii) & $|\n|+\kappa(m,\ell)+1$ & $\fc$ & $d-1+\#_{\rm odd}(\n)+2\N_0$ \\ \hline
\end{tabular}
\end{table}
%%%%%%%%%%%%%%%%%%%%%%%%%

In Corollary \ref{cor:chaos_scalar}, 
the output parameter \eqref{eq:chaos_scalar}
belongs to a single homogeneous Wiener chaos of order $q=d-1$. 
In Corollary \ref{cor:chaos_fourier}, 
the product of the output parameter and the renormalized activation has only even chaos orders, independently of $d$. 
In Corollary \ref{cor:chaos_multi}, 
the allowed orders in the Wiener chaos decomposition of the output parameter form an arithmetic progression with common difference two. 
Since $|\n|\equiv \#_{\rm odd}(\n)\pmod 2$ and 
$\kappa(m,\ell)$ is odd, all these orders are odd.
It is noteworthy that the two representations in Theorem \ref{thm:main_L2_m} have the same selection rule, although the numbers of Gaussian coordinates used in their constructions differ by $m$. Even for $m=1$, the constructions in Theorems \ref{thm:main_L2} and \ref{thm:main_L2_m} need not have the same Wiener chaos structure of the output parameters, 
although they represent the same target function. Thus, equivalence in representation does not in general imply identical Wiener chaos structures.
If every $n_j$ is even, the output parameter in Theorem \ref{thm:main_L2_m} (ii) belongs to a single homogeneous Wiener chaos, whereas that in Theorem \ref{thm:main_L2_m} (i) may have nonzero projections onto infinitely many homogeneous Wiener chaoses. 

In this sense, the joint probabilistic structure of the hidden and output parameters provides a mechanism for selecting Wiener chaos components whose contributions to the ensemble average reproduce a prescribed target function. This provides a probabilistic characterization of the learned state of a neural network.

%%%%%%%%%%%%%%%%%%%%%%%%%%
\subsection{Future directions}
\label{sec:future}
The present study opens up several directions for further mathematical
investigations, which we briefly discuss below.
\begin{enumerate}
\item[\textup{(i)}] \textbf{Extension from random variables to stochastic processes.}
In the present study, we have constructed probabilistic representations of deterministic target functions in terms of network parameters expressed as functions of Gaussian coordinates. A natural extension is to replace these random variables with stochastic processes while retaining the functional form of a depth-2 neural network. We consider representations of the form
\[
f(t,\x)=\mathbb E\left[\mathsf{C}(t)\tanh\left(\bm{\mathsf{A}}(t)\cdot\x-\mathsf{B}(t)\right)\right],\qquad t>0,
\]
where $(\bm{\mathsf{A}}(t),\mathsf{B}(t),\mathsf{C}(t))_{t>0}$ is a stochastic process. Two complementary directions of investigation can be envisaged.

The first is to start with a prescribed deterministic time-dependent target function $f(t,\x)$ and investigate how the network parameters, or the underlying Gaussian coordinates, should evolve in time so that their ensemble average reproduces the prescribed evolution of the target function.

The second is motivated by random matrix theory, where replacing independent Gaussian coordinates of a random Hermitian matrix with independent standard Brownian motions leads to a Hermitian matrix-valued Brownian motion, whose eigenvalue process is known as Dyson Brownian motion (see \cite[Chap.~3]{Katori16}). In analogy with this construction, we may replace the Gaussian coordinates underlying our probabilistic representations with independent Brownian motions, normalized so that their joint distribution at $t=1/2$ coincides with that of the original Gaussian coordinates. It would be of particular interest to characterize the stochastic dynamics of the resulting network parameters and to investigate the properties of the function-valued stochastic process
\[
\mathsf Y(t,\x)=\mathsf{C}(t)\tanh\left(\bm{\mathsf{A}}(t)\cdot\x-\mathsf{B}(t)\right),
\]
as well as the deterministic time evolution of its expectation.
\item[\textup{(ii)}] \textbf{Extension to deep neural networks and other activation functions.}
The present study has focused on depth-2 neural networks with the hyperbolic tangent activation function. The deep ridgelet transform \cite{SHII25} and the function-space and mean-field formulations of multilayer neural networks \cite{EW20,NP23,PN26} provide mathematical starting points for extending our probabilistic representations to deeper architectures. In particular, the function-space approaches developed in \cite{EW20,PN26} for ReLU networks also motivate extensions to activation functions other than the hyperbolic tangent. It would be of particular interest to construct explicit probabilistic representations in which the network parameters are expressed as functions of a common family of independent Gaussian coordinates, and to investigate how their joint probability laws, statistical dependencies across different layers, and underlying Wiener chaos structures depend on the network architecture and the choice of activation functions.
\item[\textup{(iii)}] \textbf{Large-scale numerical investigations and quantitative validation.}
The numerical results reported in Section \ref{sec:comparison} support the realization of the probabilistic structures derived in the present study in actual neural network implementations. More systematic numerical investigations with larger ensembles of trained networks, varying network widths and learning conditions, and a wider range of target functions would be desirable. In particular, the fitting results in Section \ref{sec:comparison} indicate that the fitted value of the scale parameter $\xi$ decreases as the index $\ell$ increases. It would be of interest to investigate whether there is a scaling relation between $\ell$ and $\xi$, and how this relation depends on the target function, network width, and learning conditions. Quantitative comparisons of the empirical signed measures with their analytical counterparts, together with statistical estimates of sampling fluctuations and fitting errors, would help clarify to what extent the Gaussian structures and Wiener chaos properties identified in the present study are reflected in the parameters obtained through actual learning processes.
\end{enumerate}

%%%%%%%%%%%%%%%%%%%%%%%%%%%%%%%%%%%%%%%%%%%
%%% SEC2 %%%%%%%%%%%%%%%%%%%%%%%%%%%%%%%%%%%
%%%%%%%%%%%%%%%%%%%%%%%%%%%%%%%%%%%%%%%%%%
\SSC
{Ensemble Description and Ridgelet Transform}
\label{sec:ridgelet}
%%%%%%%%%%%%%%%%%%%%%%%%%%%%%%

%%%%%%%%%%%%%%%%%%%%%%%%%%%%%%
\subsection{Ensemble description of neural networks}

Integral representations of neural networks and their discretization have been studied in connection with the ridgelet transform \cite{SM17}. Convergence of smoothed finite models in the infinite width limit has been considered in \cite[Section 5.1]{SII21}, and convergence of regularized risk minimizers to distributions related to ridgelet spectra in the over-parameterized regime has been established in \cite[Theorems 3.3 and 3.4]{SIIA21}. Repeated training of finite-width networks has also been employed to compare learned parameters with ridgelet spectra \cite{SIIA21,SIIH19}.

Motivated by the ensemble description in statistical mechanics, we consider a different limiting procedure: we fix the width $p$ and increase the number $R$ of independent learning realizations. We first consider real-valued targets with the hyperbolic tangent activation.

Let $(\a_j^{(r)},b_j^{(r)},c_j^{(r)})_{j=1}^p$ denote the parameters
of the $r$th trained network and write
\begin{equation*}
\sM^{(r)}(\x)=\sum_{j=1}^p c_j^{(r)}
\tanh(\a_j^{(r)}\cdot\x-b_j^{(r)}).
\end{equation*}
Let $\delta_y$ denote the Dirac measure at $y\in\R$. Define the \textit{empirical signed measure}
\begin{equation*}
d\mu_p^{(r)}(\a,b)=\sum_{j=1}^p c_j^{(r)}
\prod_{k=1}^m\delta_{a_{jk}^{(r)}}(da_{k})\delta_{b_j^{(r)}}(db),
\quad \a=(a_1, a_2, \dots, a_m) \in \R^m,
\quad b \in \R.
\end{equation*}
Then $\sM^{(r)}(\x)=\int_{\R^m\times\R}\tanh(\a\cdot\x-b)\,d\mu_p^{(r)}(\a,b)$.
The \textit{pooled empirical signed measure} is
\begin{align*}
d\mu_{p,R}(\a,b)&=\frac1R\sum_{r=1}^R d\mu_p^{(r)}(\a,b)
\nonumber\\
&=\frac1R\sum_{r=1}^R\sum_{j=1}^p c_j^{(r)}
\prod_{k=1}^m\delta_{a_{jk}^{(r)}}(da_{k})\delta_{b_j^{(r)}}(db).
\end{align*}
The following \textit{strong law of large numbers} holds for ensemble sampling.
Let $\mathrm{C}_{\mathrm{b}}(\R^m\times\R)$
be the space of bounded continuous functions on $\R^m\times\R$.
%%%%%%%%%%%%%%%%%%%%%%%%%%%%%%
\begin{thm}
\label{thm:ensemble}
Fix $p\in\N$ and assume that the collections of parameters $(\a_j^{(r)},b_j^{(r)},c_j^{(r)})_{j=1}^p$, $r\in\N$, are independent and identically distributed, with
$\E[\sum_{j=1}^p|c_j^{(1)}|]<\infty$. Then the mean measure $\mu_p=\E[\mu_p^{(1)}]$ is a finite signed measure and
\begin{equation*}
\mu_{p,R}\longrightarrow\mu_p\quad\mbox{weakly, a.s.},\qquad R\to\infty.
\end{equation*}
More precisely, on a single event of probability one, the integrals against every $F\in \mathrm{C}_{\mathrm{b}}(\R^m\times\R)$ converge to $\int_{\R^m\times\R} F(\a,b)\,d\mu_p(\a,b)$.
In particular, on this event, for every $\x\in\R^m$,
\[
\lim_{R\to\infty}\frac1R\sum_{r=1}^R\sM^{(r)}(\x)
=\int_{\R^m\times\R}\tanh(\a\cdot\x-b)\,d\mu_p(\a,b).
\]
\end{thm}
\noindent
Theorem \ref{thm:ensemble} follows by an argument analogous to that of
\cite[Lemma 6, p.~628]{BBM10}. Applying the vague convergence result separately to the measures formed from the positive and negative weights, and the strong law also to their total masses, gives weak convergence. We omit the details.
No independence of nodes within a network is required.

%%%%%%%%%%%%%%%%%%%
\subsection{Ridgelet transform and reconstruction formula}
Our study is based on the integral representations
of neural networks \cite{KKS13,Mur96}
and the \textit{ridgelet transform}
\cite{Can98,Can99,INST26,Mur96,Rub98,SHII25,SII21,SM17}.

The ensemble description in Section 2.1 motivates us to study integral representations of depth-2 neural networks in terms of output-weighted densities on the hidden-parameter space. For a density $T(\a,b)$ with respect to Lebesgue measure on $\R^m\times\R$, we define the integral transform
\begin{equation}
\cM[T](\x)=\int_{\R^m\times\R}\th(\a\cdot\x-b)T(\a,b)d\a\,db,\qquad \x\in\R^m.
\label{eq:machine2}
\end{equation}
The function $T(\a,b)$ represents an output-weighted density on the hidden-parameter space, rather than a probability density.
It should be emphasized that
the original formula \eqref{eq:machine1}
is nonlinear with respect to
the parameters $(\a_j, b_j, c_j)_{j=1}^p$,
while the integral formula \eqref{eq:machine2}
is linear with respect to the
output-weighted density $T$;
for any $\alpha_1, \alpha_2 \in \C$, 
\begin{equation*}
\cM[\alpha_1 T_1+\alpha_2 T_2](\x)
=\alpha_1 \cM[T_1](\x)
+ \alpha_2 \cM[T_2](\x), 
\quad \x \in \R^m.
\end{equation*}

In the present study, for a given function $f$, 
we seek an output-weighted density $T$ that reproduces $f$ without performing any learning process. 
We use the 
\textit{constructive universal approximation theorem}
for learning machines of Sonoda et al. \cite{SHII25,SII21,SM17}.
The idea of their theory is the following. 
We regard the 
learning equation \eqref{eq:equation} as the 
\textit{dual ridgelet transform} $\cR^{\dagger}$ of $T$; 
$f=\cM[T] \equiv \cR^{\dagger}[T]$. 
The \textit{normalized ridgelet transform} $\cR_\rho$ provides a right inverse
of $\cM$ on the target class specified below, rather than a two-sided
inverse. In general $\cM$ is not injective.
For $f(\x) \in \C$, $\x \in \R^m$, the Fourier
transform is defined as
\begin{equation}
\cF[f](\k) = \widehat{f}(\k)
:= \int_{\R^m} f(\x) e^{-i \k \cdot \x} d \x
\label{eq:Fourier1}
\end{equation}
for $\k \in \R^m$.
Then the inverse Fourier transform is given by
\begin{equation*}
\cF^{-1}[\widehat{f}](\x)
=\frac{1}{(2 \pi)^{m}} 
\int_{\R^m} \widehat{f}(\k) e^{i \k \cdot \x} d \k.
\end{equation*}
Up to the normalization factor $1/(2\pi)^m$, 
the integral kernel $e^{i \k \cdot \x}$ of 
$\cF^{-1}$ is simply the complex conjugate of
the integral kernel $e^{-i \k \cdot \x}$ of 
$\cF$.
The depth-2 neural network
is expressed by the integral transform
\eqref{eq:machine2}, where the activation function
\eqref{eq:tanh} plays a role of 
integral kernel corresponding to $e^{-i \k \cdot \x}$
in the Fourier transform \eqref{eq:Fourier1}. 
A right inverse $\cR_\rho[f]$ can also be given as
an integral transformation. 

For an integral kernel $\rho(x) \in \C$, $x \in \R$, 
we write the complex conjugate of the
Fourier transform as
$\overline{\widehat{\rho}(k)} \in \C$, $k \in \R$.
The Fourier transform
of the hyperbolic tangent \eqref{eq:tanh} is written as
$\widehat{\sigma}(k)$, $ k \in \R$.
For $m\in\mathbb N$, provided that the integral is absolutely convergent, define the pairing by
\begin{equation}
\dblpar{\sigma, \rho}_m
:= (2 \pi)^{m-1} \int_{\R\setminus\{0\}} \frac{
\widehat{\sigma}(k)
\overline{\widehat{\rho}(k)}
}{|k|^m} d k. 
\label{eq:bilinear}
\end{equation}
We use the following restricted version of the admissibility condition
of Sonoda and Murata \cite{SM17}.
%%%%%%%%%%%%%%%%%%%%%%%%%%%%%%%
\begin{introdf}\label{thm:admissible}
Let \(\sigma\in\mathcal S'(\mathbb R)\) and \(\rho\in\mathcal S(\mathbb R)\), and assume that \(\widehat\sigma\) is represented by a locally integrable function on \(\mathbb R\setminus\{0\}\). The pair \(\{\sigma,\rho\}\) is said to be admissible if
\[
0<|\dblpar{\sigma,\rho}_m|<\infty.
\]
\end{introdf}
%%%%%%%%%%%%%%%%%%%%%

%%%%%%%%%%%%%%%%%%%%%%%
\begin{thm}[Reconstruction formula, {\cite[Theorem 5.6]{SM17}}]
\label{thm:reconstruction}
Let $\sigma(x)=\tanh x$, 
$\rho (x) \in\mathcal S(\R)$ with 
$\int_\R \rho(x) dx=0$,
and assume that $\{\sigma,\rho\}$ is admissible. 
Let \(f\) be a continuous function on 
$\mathbb R^m$, and assume that both $f$ and 
$\widehat f$ belong to $L^1(\mathbb R^m)$.
Then, the ridgelet transform given by
\begin{equation}
\cR_{\rho}[f](\a,b) := \frac{1}{\dblpar{\sigma, \rho}_m}
\int_{\R^m} f(\x) \overline{\rho(\a \cdot \x-b)} d \x,
\quad (\a, b) \in \R^m \times \R
\label{eq:ridgelet1}
\end{equation}
provides a right inverse of $\cM$ in \eqref{eq:machine2} 
in the sense that
\begin{equation}
f(\x)=\cM[\cR_{\rho}[f]](\x), \quad \x \in \R^m.
\label{eq:machine3}
\end{equation}
Here the integral is understood with the $b$ integration first and
with $\varepsilon<|\a|<L$, followed by $\varepsilon\downarrow0$
and $L\uparrow\infty$. 
If \(\mathcal R_\rho[f]\in L^1(\mathbb R^{m+1})\), the boundedness of \(\tanh\) ensures that the integral in \eqref{eq:machine3} is absolutely convergent and that the order of integration can be interchanged.
\end{thm}
%%%%%%%%%%%%%%%%%%%%%%%%%%%%%%%%%
\vskip 0.3cm
\noindent
It is obvious that
the ridgelet transform \eqref{eq:ridgelet1} is
linear with respect to $f$; for any 
$\alpha_1, \alpha_2 \in \C$, 
\begin{equation*}
\cR_{\rho}[ \alpha_1 f_1 + \alpha_2 f_2](\a, b)
=\alpha_1 \cR_{\rho}[f_1](\a, b) 
+ \alpha_2 \cR_{\rho}[f_2](\a, b), 
\quad (\a, b) \in \R^m \times \R.
\end{equation*}
Equation \eqref{eq:machine3} is called the 
\textit{reconstruction formula}
\cite{SHII25,SII21,SM17}.

To derive the probabilistic representations stated in Section 1, we use the following family of 
\textit{ridgelet functions}:
\begin{equation}
\rho_{m,\ell,\xi}(x):=h_{\kappa(m,\ell)}(\xi x)w(\xi x),
\quad x\in\R,\quad m,\ell\in\N,\quad \xi>0.
\label{eq:rho3}
\end{equation}
These are Schwartz functions with zero integral, by Hermite orthogonality. As shown in Section \ref{sec:proof_K}, the integral defining the pairing is absolutely convergent, and the pairing satisfies
\begin{equation}
\dblpar{\sigma,\rho_{m,\ell,\xi}}_m=\Delta_{m,\ell,\xi}.
\label{eq:K1}
\end{equation}
Since $0<|\Delta_{m,\ell,\xi}|<\infty$ as mentioned 
in Section 1.2, the pair $\{\sigma,\rho_{m,\ell,\xi}\}$ is admissible.

By Theorem \ref{thm:reconstruction}, the output-weighted density in \eqref{eq:machine2} for a target $f$ satisfying its hypotheses is given by
\begin{align}
T_{m, \ell, \xi}(\a, b)
&=T_{m, \ell, \xi}[f](\a, b) \nonumber\\
&=\frac{1}{\Delta_{m,\ell,\xi}}
\int_{\R^m} f(\x) 
\overline{\rho_{m, \ell, \xi}(\a \cdot \x-b)} d \x,
\quad (\a, b) \in \R^m \times \R,
\label{eq:T3_1}
\end{align}
$\ell \in \N$, $\xi >0$.
The reconstruction formula \eqref{eq:machine3}
of Theorem \ref{thm:reconstruction} implies, for targets satisfying its hypotheses,
the following integral, understood as in that theorem,
\begin{equation}
f(\x)=\int_{\R^m \times \R} \tanh(\a \cdot \x-b)
T_{m, \ell, \xi}(\a, b) d \a d b,
\quad \x \in \R^m,
\label{eq:reconst_T1}
\end{equation}
$\ell \in \N$, $\xi >0$.

%%%%%%%%%%%%%%%%%%%%%%%%%%%%%%%%%%%%%%%%%%%
%%% SEC3 %%%%%%%%%%%%%%%%%%%%%%%%%%%%%%%%%%%
%%%%%%%%%%%%%%%%%%%%%%%%%%%%%%%%%%%%%%%%%%
\SSC
{Explicit Formulas for the Ridgelet Transforms}
\label{sec:T}
%%%%%%%%%%%%%%%%%%%%%%%%%%%%%%

%%%%%%%%%%%%%%%%%%%%%%%%%%%%
In this section, we derive explicit formulas for the normalized ridgelet transforms
\eqref{eq:T3_1} associated with the Gaussian-weighted Hermite basis functions
in Section \ref{label:main}. 
%%%%%%%%%%%%%%%%%%%%%%%%%%%%%%
\subsection{Single-component case}
\label{sec:m=1}
%%%%%%%%%%%%%%%%%%%%%%%%%%%%
First we consider the
simple case with 
a single-component $m=1$,
that is, $x \in \R$ for $f(x)$.
For $f\in\mathcal S(\R)$ and $t>0$, define the heat semigroup by
\begin{equation*}
\exp(t\cD^2)f(x):=\frac{1}{\sqrt{4\pi t}}
\int_\R e^{-(x-y)^2/(4t)}f(y)\,dy.
\end{equation*}
The Fourier transform of the heat kernel is $e^{-tk^2}$, so
\[
\exp(t\cD^2)f(x)=\frac{1}{2\pi}\int_\R e^{-tk^2}\widehat f(k)e^{ikx}\,dk.
\]
In particular, the semigroup property follows by multiplication of these
Fourier multipliers. 
The following is proved.
%%%%%%%%%%%%%%%%%%%%%%%%%%%%%%%%%
\begin{prop}
\label{thm:Tell}
Consider arbitrary, but fixed $\ell \in \N$ and
$\xi >0$. 
\begin{description}
\item[\textmd{\textup{(i)}}]
Let $f\in\mathcal S(\R)$ and $a\ne0$, $b\in\R$.
Then 
\begin{align}
T_{1, \ell, \xi}[f](a,b) =
%\nonumber\\
%&=
\frac{1}{\Delta_{1,\ell,\xi}}
\frac{1}{\sqrt{2^{\kappa(1,\ell)} \kappa(1,\ell)!}}
\frac{{\rm sgn}(a)}{(\xi a)^{\kappa(1,\ell)+1}}
\cD^{\kappa(1,\ell)} 
\exp \left( \frac{1}{4 \xi^2 a^2} \cD^2 \right) 
f\left( \frac{b}{a} \right).
\label{eq:Tell}
\end{align}
\item[\textmd{\textup{(ii)}}]
Under the same assumptions,
\eqref{eq:Tell} is written as follows,
\begin{align}
T_{1, \ell, \xi}[f](a,b) &=
i \frac{(-1)^{\ell}}{\Delta_{1,\ell,\xi}}
\frac{1}{\sqrt{2^{\kappa(1,\ell)} \kappa(1,\ell)!}} 
\frac{\sgn(a)}{(\xi a)^{\kappa(1,\ell)+1}} 
\nonumber\\
& \quad 
\times
\frac{1}{2 \pi}
\int_{-\infty}^{\infty} \widehat{f}(k)
k^{\kappa(1,\ell)}
e^{-k^2/(4 \xi^2 a^2)+i k b/a} dk.
\label{eq:Tell2}
\end{align}
\end{description}
\end{prop}
%%%%%%%%%%%%%%%%%%%%%%%%%%%%%%%
\vskip 0.3cm
\noindent
The proof is given in Section \ref{sec:Tell}.
%%%%%%%%%%%%%%%%%%%%%%%%%
%%%%%%%%%%%%%%%%%%%%
%%%%%%%%%%%%%%%%%%%%%%%%%
We now evaluate the integral \eqref{eq:T3_1} explicitly for the Gaussian-weighted Hermite basis functions and for the Fourier basis functions. 

%%%%%%%%%%%%%%%%%%%%%%%%%%%%%%%%%
\begin{lem}
\label{thm:Tell_exact}
Consider arbitrary, but fixed $\ell \in \N$ and
$\xi >0$. 
\begin{description}
\item[\textmd{\textup{(i)}}]
For $n \in \N_0$, $(a, b) \in \R^2$,
\begin{align}
T_{1, \ell, \xi}[h_n(x) w(x)](a,b)
&= -\frac{1}{\Delta_{1,\ell,\xi}}
\sqrt{
\tbinom{n+\kappa(1,\ell)}{n}
}
%\sqrt{\frac{(n+\kappa(1,\ell))!}{n! \kappa(1,\ell)!}}
\frac{(\xi a)^n}{(1+(\xi a)^2)^{(n+\kappa(1,\ell)+1)/2}} 
\nonumber\\
& \quad
\times h_{n+\kappa(1,\ell)} \left(
\frac{\xi b}{\sqrt{1+(\xi a)^2}} \right)
w \left(
\frac{\xi b}{\sqrt{1+(\xi a)^2}} \right).
\label{eq:T_varphi}
\end{align}
\item[\textmd{\textup{(ii)}}]
For $p\in\R$, $a\ne0$ and $b\in\R$, 
\begin{align}
T_{1, \ell, \xi}[\phi_p(x)](a,b)
&= i \frac{(-1)^{\ell}}{\Delta_{1,\ell,\xi}}
\frac{1}{2^{\ell+1} \sqrt{\pi \kappa(1,\ell)!}}
\frac{{\rm sgn}(a)}{(\xi a)^{\kappa(1,\ell)+1}}
p^{\kappa(1,\ell)} e^{ip b/a}
e^{-p^2/(2 \xi a)^2}.
\label{eq:T_phi}
\end{align}
\end{description}
\end{lem}
%%%%%%%%%%%%%%%%%%%%%%%%
\vskip 0.3cm
\noindent
The proof is given in Section \ref{sec:proof_T_exact}.

%%%%%%%%%%%%%%%%%%%%%%%%%%%%%%
\subsection{Multi-component case}
\label{sec:multi}
%%%%%%%%%%%%%%%%%%%%%%%%%%%%
Now we consider the general case
with $m \in \N$ for $\x \in \R^m$.
Given $(\a, b) \in \R^m \times \R$, 
the ridgelet transform \eqref{eq:T3_1} is defined
by the integral over $\x \in \R^m$. 
Let $a :=|\a|$ and assume $a \not=0$.
We write the unit vector in the direction of $\a$ as
$\widehat{\a}
=(\widehat{a}_1, \dots, \widehat{a}_m) :=\a/a$.
We decompose $\x$ into its parallel and perpendicular components:
\[
\x=x_{\parallel}\widehat{\a}+\y,\qquad
x_{\parallel}\in\R,\quad \y\in(\R\widehat{\a})^{\perp}.
\]
Then $\a\cdot\x-b=a x_{\parallel}-b$.
Hence \eqref{eq:T3_1} is written as
\begin{align}
T_{m, \ell, \xi}[f](\a, b)
&=\frac{1}{\Delta_{m,\ell,\xi}}
\int_{\R} d x_{\parallel} \int_{(\R \widehat{\a})^{\perp}} d \y \,
f(x_{\parallel} \widehat{\a}+\y) 
\rho_{m,\ell,\xi}(a x_{\parallel}-b),
\nonumber\\
&=\frac{1}{\Delta_{m,\ell,\xi}}
\int_{\R} d x_{\parallel} \int_{(\R \widehat{\a})^{\perp}} d \y \,
f(x_{\parallel} \widehat{\a}+\y) 
\nonumber\\
& \hskip 2.5cm \times
\frac{1}{\sqrt{2^{\kappa(m,\ell)} \kappa(m,\ell)! \pi}}
H_{\kappa(m,\ell)}(\xi(a x_{\parallel} -b))
e^{-(\xi(a x_{\parallel} -b))^2}, 
\label{eq:ridgelet1b}
\end{align}
for $\a=a \widehat{\a} \in \R^m$, 
$b \in \R$ \cite{SM17}.

For a function of a multi-component input $f:\R^m\to\C$,
the derivative of order $\bnu=(\nu_1, \nu_2, \dots \nu_m)$ in $\N_0^m$
at $\x=\balpha$ is defined by
\begin{equation*}
\left.
f^{(\bnu)}(\balpha)
= \cD^{\bnu} f(\balpha)
:=
\prod_{j=1}^m \partial_{x_j}^{\nu_j} 
f(\x) \right|_{\x=\balpha},
\end{equation*}
where 
$\partial_{x_j}:=\frac{\partial}{\partial x_j}$,
$j=1,2, \dots, m$.
For $f\in\mathcal S(\R^m)$, $t>0$, and a unit vector $\widehat{\u}$, define the directional heat semigroup by
\[
e^{t(\widehat{\u}\cdot\nabla)^2}f(\x)
=\frac{1}{\sqrt{4\pi t}}\int_{\R}e^{-s^2/(4t)}f(\x-s\widehat{\u})\,ds.
\]
For $j\in\N_0$ define
\begin{equation}
\cS_{t,j,\widehat{\u}}f
:=(\widehat{\u}\cdot\nabla)^j e^{t(\widehat{\u}\cdot\nabla)^2}f.
\label{eq:S}
\end{equation}

%%%%%%%%%%%%%%%%%%%%%%%%%%%%%
\begin{lem}
\label{thm:S}
Let $\nabla :=(\partial_{x_1}, \dots, \partial_{x_m})^{\sf T}$.
Assume that $f\in\mathcal S(\R^m)$, $t>0$, $j \in \N_0$, 
and $\widehat{\u}$ is a unit vector. 
Then \eqref{eq:S} is written as 
\begin{equation}
\cS_{t, j, \widehat{\u}} f(\x)
=\frac{1}{\sqrt{4 \pi t}} 
(\widehat{\u} \cdot \nabla)^{j}
\int_{\R} f(\x-s \widehat{\u}) e^{-s^2/(4t)} ds,
\quad \x \in \R^m. 
\label{eq:S2}
\end{equation}
\end{lem}
%%%%%%%%%%%%%%%%%%%%%%
\noindent
The proof is given in Section \ref{sec:proof_S}.

%%%%%%%%%%%%%%%%%%%%%%%%
\begin{rem}
When $m=1$ and $\widehat{\u}=1$, the directional heat kernel is the one-dimensional heat kernel, and $\cS_{t,j,1}f=\cD^j e^{t\cD^2}f=e^{t\cD^2}\cD^j f$.
\end{rem}

Proposition \ref{thm:Tell} is generalized as follows.
%%%%%%%%%%%%%%%%%%%%%%%%%%%%%%%
\begin{prop}
\label{thm:T_multi}
For $\ell\in\N$, $\xi>0$, assume $f\in\mathcal S(\R^m)$ and $\a\ne\bm0$. Then the ridgelet transform is given by
\begin{align}
T_{m, \ell, \xi}[f](\a, b)
&=\frac{1}{\Delta_{m,\ell,\xi}}
\frac{1}{\sqrt{2^{\kappa(m,\ell)} \kappa(m,\ell)!}}
\frac{1}{(\xi a)^{\kappa(m,\ell)+1}}
\nonumber\\
& \quad \times
\int_{\y \in (\R \widehat{\a})^{\perp}}
\cS_{1/(2 \xi a)^2, \kappa(m,\ell), \widehat{\a}} \,
f\left( \frac{b}{a} \widehat{\a}+\y \right) d \y,
\quad \a\ne\bm0,\ b\in\R,
\label{eq:Tell_multi}
\end{align}
where $a=|\a|$ and $\widehat{\a}=\a/a$.
\end{prop}
%%%%%%%%%%%%%%%%%%%%%%%%%%%
\vskip 0.3cm
\noindent
The proof is given in Section \ref{sec:proof_T_multi}.
Lemma \ref{thm:Tell_exact} \textup{(i)} is extended 
as follows.
%%%%%%%%%%%%%%%%%%%%%%%%%%%%%%%%%
\begin{lem}
\label{thm:Tell_exact_m}
Consider arbitrary, but fixed $\ell \in \N$ and
$\xi >0$. 
For $\n \in \N_0^m$, $(\a, b) \in \R^m \times \R$,
\begin{align}
T_{m, \ell, \xi}[h_{\n}(\x) w(\x)](\a,b)
&= 
-\frac{1}{\Delta_{m,\ell,\xi}}
\sqrt{
\tbinom{|\n|+\kappa(m,\ell)}{n_1, \ldots, n_m, \kappa(m,\ell)}
}
\frac{\prod_{j=1}^m(\xi a_j)^{n_j}}{(1+(\xi a)^2)^{(|\n|+\kappa(m,\ell)+1)/2}} 
\nonumber\\
& \quad
\times h_{|\n|+\kappa(m,\ell)} \left(
\frac{\xi b}{\sqrt{1+(\xi a)^2}} \right)
w \left(
\frac{\xi b}{\sqrt{1+(\xi a)^2}} \right)
, 
\label{eq:T_exact_m}
\end{align}
where $a=|\a|$ and a factor with exponent zero is interpreted as one. For $a>0$, the numerator equals $(\xi a)^{|\n|}\prod_{j=1}^m\widehat a_j^{n_j}$. This formula also holds at $\a=\bm0$.
\end{lem}
%%%%%%%%%%%%%%%%%%%%%%%%
\vskip 0.3cm
\noindent
The proof is given in Section \ref{sec:proof_T_exact_m}.

%%%%%%%%%%%%%%%%%%%%%%%%%%%%%%%%%%%%%%%%%%%%
%%% SEC4 %%%%%%%%%%%%%%%%%%%%%%%%%%%%%%%%%%
%%%%%%%%%%%%%%%%%%%%%%%%%%%%%%%%%%%%%%%%%%%
\SSC
{Proofs}
\label{sec:proofs}
%%%%%%%%%%%%%%%%%%%%%%%%%%%%%%
For each of the three main theorems, we first establish the equivalences stated in the corresponding proposition. In each case, we then directly derive the probabilistic representation given in part (i) of that proposition. The representations stated in the main theorems follow from these equivalences. For the Gaussian-weighted Hermite basis functions we use the explicit formulas for the ridgelet transforms in Section 3 and the reconstruction formula. For the Fourier basis functions we evaluate the corresponding integral with the renormalized activation. The calculations are carried out for general $\xi>0$, yielding also Proposition \ref{prop:scale}.

\subsection{Evaluation of the pairing}
\label{sec:proof_K}
%%%%%%%%%%%%%%%%%%%%%%%%%%%%%
We can show that 
the Fourier transforms of
$\sigma(x)$, $x \in \R$ given by \eqref{eq:tanh}
and of the integral kernels 
$\rho_{m, \ell, \xi}$, $m \in \N$, 
$\ell \in \N$, $x \in \R$ 
given by \eqref{eq:rho3} are 
\begin{align}
\widehat{\sigma}(k) &=
- \frac{i \pi}{\sinh(\pi k/2)},
\label{eq:sigma_hat}
\\
\widehat{\rho}_{m, \ell, \xi}(k) &
=
\frac{1}{\xi
\sqrt{2^{\kappa(m,\ell)} \kappa(m,\ell)!}}
\left(- \frac{i k}{\xi} \right)^{\kappa(m,\ell)}
e^{-k^2/(4 \xi^2)},
\quad \ell \in \N,
\label{eq:rho_hat}
\end{align}
$k \in \R$,
where the first transform is understood in the principal-value sense.

Using \eqref{eq:sigma_hat} and the complex conjugate of \eqref{eq:rho_hat} in
\eqref{eq:bilinear}, and the evenness of the resulting integrand, gives
\begin{align*}
\dblpar{\sigma,\rho_{m,\ell,\xi}}_m
&=\frac{-i(2\pi)^m}{\xi\sqrt{2^{\kappa(m,\ell)}\kappa(m,\ell)!}}
\left(\frac{i}{\xi}\right)^{\kappa(m,\ell)}
\int_0^\infty\frac{k^{\kappa(m,\ell)-m} e^{-k^2/(4\xi^2)}}{\sinh(\pi k/2)}dk\\
&=K_{m,\ell}\xi^{-\kappa(m,\ell)-1}\cI_\xi(\kappa(m,\ell)-m).
\end{align*}
The integrand in the pairing is locally integrable since $\kappa(m,\ell)-m>0$.
The integrand of $\cI_\xi(s)$ is asymptotic to
$\frac{2}{\pi} k^{s-1}$ at zero and to
$2k^s e^{-k^2/(4\xi^2)-\pi k/2}$ at infinity.
It is strictly positive on $(0,\infty)$, so the integral is finite
and positive for $s>0$. The absolute convergence follows from these bounds, and the resulting expression is $\Delta_{m,\ell,\xi}$ by its definition in Section 1.2. This proves \eqref{eq:K1} and admissibility.

%%%%%%%%%%%%%%%%%%%%%
\subsection{
Proof of Proposition \ref{thm:Tell}}
\label{sec:Tell}
%%%%%%%%%%%%%%%%%%%%%%%%%%%%%%%%
For $a\ne0$, Rodrigues' formula gives
\begin{align*}
T_{1,\ell,\xi}[f](a,b)
&=\frac{(-1)^{\kappa(1,\ell)}}{\Delta_{1,\ell,\xi}\sqrt{2^{\kappa(1,\ell)}\kappa(1,\ell)!}(\xi a)^{\kappa(1,\ell)}}
\int_\R f(y)\cD_y^{\kappa(1,\ell)} w(\xi(ay-b))\,dy\\
&=\frac{1}{\Delta_{1,\ell,\xi}\sqrt{2^{\kappa(1,\ell)}\kappa(1,\ell)!}(\xi a)^{\kappa(1,\ell)}}
\int_\R f^{(\kappa(1,\ell))}(y)w(\xi(ay-b))\,dy.
\end{align*}
All boundary terms vanish in the $\kappa(1,\ell)$  integrations by parts because
$f$ and the Gaussian kernel are Schwartz functions. With
$t=1/(4\xi^2a^2)$, the heat kernel at $b/a-y$ equals
$\xi|a|w(\xi(ay-b))$. Hence the last integral is
$(\xi|a|)^{-1}(\exp(t\cD^2)f^{(\kappa(1,\ell))})(b/a)$.
Since $\kappa(1,\ell)=2\ell+1$ is odd and differentiation commutes with the heat semigroup,
this proves \eqref{eq:Tell}. Fourier inversion gives
\[
\Big(\cD^{\kappa(1,\ell)}\exp(t\cD^2)f
\Big)(x)=\frac{1}{2\pi}
\int_\R (ik)^{\kappa(1,\ell)} e^{-tk^2}\widehat f(k)e^{ikx}\,dk.
\]
The integral is absolutely convergent, and $i^{\kappa(1,\ell)}=i(-1)^\ell$ gives
\eqref{eq:Tell2}. This proves both assertions.

\subsection{
Proof of Lemma \ref{thm:Tell_exact}}
\label{sec:proof_T_exact}
%%%%%%%%%%%%%%%%%%%%%%%%%%%%%
\begin{description}
\item[\textmd{\textup{(i)}}]
We use the formula \eqref{eq:Tell}
given in Proposition \ref{thm:Tell} \textup{(i)}.
By Rodrigues' formula \eqref{eq:Hermite2}
of the Hermite polynomials
with \eqref{eq:w} and \eqref{eq:hn}, 
we have 
\begin{align*}
T_{1, \ell, \xi}[h_n(x) w(x)](a,b)
&
=\frac{1}{\Delta_{1,\ell,\xi}}
\frac{1}{\sqrt{2^n n! \pi}}
\frac{1}{\sqrt{2^{\kappa(1,\ell)} \kappa(1,\ell)!}}
\frac{{\rm sgn}(a)}{(\xi a)^{\kappa(1,\ell)+1}}
\nonumber\\
& \quad \times
(-1)^n
\cD^{\kappa(1,\ell)} 
\exp \left( \frac{1}{4 \xi^2 a^2} \cD^2 \right) 
\cD^n e^{-x^2} \Big|_{x=b/a}
\end{align*}
By the heat semigroup properties established above,
\[\exp \left( \frac{1}{4 \xi^2 a^2} \cD^2 \right) \cD^n 
= \cD^n \exp \left( \frac{1}{4 \xi^2 a^2} \cD^2\right),
\]
and Gaussian convolution by completing the square gives
\[
\exp \left( \frac{1}{4 \xi^2 a^2} \cD^2\right) e^{-x^2}
=\frac{\xi |a|}
{\sqrt{1+(\xi a)^2}}
e^{-(\xi a x)^2/\{1+(\xi a)^2\}}.
\]
Hence, the above is written as
\begin{align*}
T_{1, \ell, \xi}[h_n(x) w(x)](a,b)
&
=\frac{1}{\Delta_{1,\ell,\xi}}
\frac{1}{\sqrt{2^n n! \pi}}
\frac{1}{\sqrt{2^{\kappa(1,\ell)} \kappa(1,\ell)!}}
\frac{{\rm sgn}(a)}{(\xi a)^{\kappa(1,\ell)+1}}
\nonumber\\
& \quad \times
(-1)^n
\frac{\xi |a|}{\sqrt{1+(\xi a)^2}}
\cD^{n+\kappa(1,\ell)} 
e^{-(\xi a x)^2/\{1+(\xi a)^2\}}
\Big|_{x=b/a}.
\end{align*}
By Rodrigues' formula \eqref{eq:Hermite2}
of the Hermite polynomials, 
\begin{align*}
&\cD^{\kappa(1,\ell)+n} 
e^{-(\xi a x)^2/\{1+(\xi a)^2\}}
\Big|_{x=b/a}
\nonumber\\
& \quad
=(-1)^{n+\kappa(1,\ell)}
\left( \frac{(\xi a)^2}
{1+(\xi a)^2} \right)^{(n+\kappa(1,\ell))/2}
H_{n + \kappa(1,\ell)} 
\left( {\rm sgn}(a) 
\frac{\xi b}{\sqrt{1+(\xi a)^2}} 
\right)\nonumber\\
&\qquad\times e^{-(\xi b)^2/\{1+(\xi a)^2\}}.
\end{align*}
By the parity of Hermite polynomials,
\[
{\rm sgn}(a)H_{n+\kappa(1,\ell)}\left({\rm sgn}(a)
\frac{\xi b}{\sqrt{1+(\xi a)^2}}\right)
=({\rm sgn}(a))^n H_{n+\kappa(1,\ell)}\left(
\frac{\xi b}{\sqrt{1+(\xi a)^2}}\right).
\]
and thus,
we obtain
\begin{align*}
T_{1, \ell, \xi}[h_n(x) w(x)](a,b)
&= -\frac{1}{\Delta_{1,\ell,\xi}}
\frac{1}{\sqrt{2^n n! \pi}}
\frac{1}{\sqrt{2^{\kappa(1,\ell)} \kappa(1,\ell)!}}
\frac{1}{(a \xi)^{\kappa(1,\ell)+1}}
\nonumber\\
& \quad \times
\left( \frac{(\xi a)^2}{1+(\xi a)^2} \right)^{(n+\kappa(1,\ell)+1)/2}
\nonumber\\
&\quad\times ({\rm sgn}(a))^n H_{n+\kappa(1,\ell)}
\left( \frac{\xi b}{\sqrt{1+(\xi a)^2}} \right)
e^{-(\xi b)^2/\{1+(\xi a)^2\}}.
\end{align*}
By \eqref{eq:w}--\eqref{eq:hn}, this is written as
\eqref{eq:T_varphi}.
The formula extends to $a=0$ by dominated convergence in the defining integral (with the convention $a^0=1$).

\item[\textmd{\textup{(ii)}}]
For $a\ne0$, the defining integral for $\phi_p$ is absolutely
convergent. Substitute $v=\xi(ay-b)$.
Rodrigues' formula and $(\kappa(1,\ell))$ integrations by parts, with vanishing
boundary terms, give
\[
\int_{\R}e^{isv}h_{\kappa(1,\ell)}(v)w(v)\,dv
=\frac{(is)^{\kappa(1,\ell)}}{\sqrt{2^{\kappa(1,\ell)}\kappa(1,\ell)!}}e^{-s^2/4}.
\]
Consequently,
\[
T_{1,\ell,\xi}[\phi_p](a,b)=
\frac{e^{ipb/a}}{\sqrt{2\pi}\xi|a|\Delta_{1,\ell,\xi}}
\frac{(ip/(\xi a))^{\kappa(1,\ell)}}{\sqrt{2^{\kappa(1,\ell)}\kappa(1,\ell)!}}
e^{-p^2/(4\xi^2a^2)}.
\]
This gives \eqref{eq:T_phi}.
\end{description}

%%%%%%%%%%%%%%%%%%%%%%%%%%%%%%
\subsection{
Proof of Proposition \ref{cor:main_L2}}
\label{sec:proof_main_L2_equivalence}

\begin{description}
\item[\textup{(i)}] In the Gaussian construction of the theorem, put
$R=U^2/V^2$. The squared norms are independent gamma variables
with unit rate and shapes $(n+1)/2$ and $\ell$. Thus $R/(1+R)$ has the
stated beta law. Taking $X=\operatorname{arsinh}\sqrt R$
gives the two parameter functions in \textup{(i)}.
\item[\textup{(ii)}] Put $R=H/(1-H)$, where
$H\sim\rBeta(\tfrac{n+1}{2},\ell)$. The change of variables
$H=R/(1+R)$ gives $R\sim\rBeta^{\prime}(\tfrac{n+1}{2},\ell)$.
Since $R=\sinh^2 X$ in (i), the stated functions
$\fa$ and $\fb$ follow immediately.

\item[\textup{(iii)}] For independent $U\sim\chi_{n+1}$ and
$V\sim\chi_{2\ell}$, the variables $U^2/2$ and $V^2/2$
are independent gamma variables with unit rate and shapes
$(n+1)/2$ and $\ell$, respectively, as follows from their densities; see also \cite{Fel68,JKB95}.
The change of variables to their ratio and sum (or direct integration)
gives $U^2/V^2\sim\rBeta^{\prime}(\tfrac{n+1}{2},\ell)$.
Substitution of $R=U^2/V^2$ in \textup{(ii)} proves \textup{(iii)}.

\end{description}
The denominator $V$ is positive almost surely; the parameter functions may be assigned arbitrary values on the exceptional null sets.
All transformations are independent of $G$ and leave the output
parameter and the normalization constant $c(n,\ell)$ unchanged.
Consequently the parameter triples have the same joint law. This proves Proposition \ref{cor:main_L2}.

%%%%%%%%%%%%%%%%%%%%%%%
\subsection{Proof of Theorem \ref{thm:main_L2}}
\label{sec:proof_main_L2}
By Proposition \ref{cor:main_L2}, it suffices to establish the probabilistic representation in terms of the collection $\{G,X\}$ given in \textup{(i)} of that proposition.
Applying the exact result \eqref{eq:T_varphi}
in Lemma \ref{thm:Tell_exact}
to the reconstruction formula
\eqref{eq:reconst_T1} with $m=1$,
we obtain
\begin{align*}
h_n(x) w(x) 
&=
-\frac{1}{\Delta_{1,\ell,\xi}}
\sqrt{\tbinom{n+\kappa(1,\ell)}{n}}
%\sqrt{\frac{(n+\kappa(1,\ell))!}{n! (2 \ell+1)!}}
%\nonumber\\
%& %\quad
%\times 
\int_{\R} d a \int_{\R} db \,
\tanh(ax-b)
\frac{(\xi a)^n}{(1+(\xi a)^2)^{n/2+\ell+1}} 
%\nonumber\\
%& \quad
%\times 
\nonumber\\
&\hskip 5cm 
\times h_{n+\kappa(1,\ell)} \left(
\tfrac{\xi b}{\sqrt{1+(\xi a)^2}} \right)
w \left(
\tfrac{\xi b}{\sqrt{1+(\xi a)^2}} \right),
\end{align*}
$x \in \R$, $n \in \N_0$
for any $\ell \in \N$ and $\xi>0$.
The integrand is invariant under $(a,b)\mapsto(-a,-b)$
by the parity of the Hermite polynomial and of $\tanh$.
We may therefore restrict to $a>0$ and multiply the integral by two.
We change the integration variables as
$(a, b) \in (0,\infty)\times\R \to (\eta, g) \in (0,1) \times \R$ by
\begin{equation}
\eta = \frac{(\xi a)^2}{1+(\xi a)^2},
\qquad
g = \frac{\xi b}{\sqrt{1+(\xi a)^2}},
\label{eq:eta_kappa1}
\end{equation}
which are inverted as
\begin{equation}
a=a(\eta; \xi)
=\frac{1}{\xi} \sqrt{\frac{\eta}{1-\eta}},
\quad
b=b(\eta, g; \xi)=
\frac{g}{\xi} \frac{1}{\sqrt{1-\eta}}.
\label{eq:eta_kappa2}
\end{equation}
Since $a$ depends only on $\eta$, the Jacobian matrix is triangular, and
\[
\left|\frac{\partial(a,b)}{\partial(\eta,g)}\right|
=\frac{1}{2\xi^2\sqrt\eta(1-\eta)^2}.
\]
Multiplying this by 
$2(\xi a)^n (1+\xi^2a^2)^{-(n/2+\ell+1)}$
gives $\xi^{-2}\eta^{(n-1)/2}(1-\eta)^{\ell-1}$.
Then the above equality is written as
\begin{align*}
h_n(x) w (x)
&= c(n, \ell, \xi) 
\int_{-\infty}^{\infty} d g 
\frac{e^{-g^2}}{\sqrt{\pi}} 
\int_0^1 d \eta \, 
\frac{\eta^{\frac{n+1}{2}-1} (1-\eta)^{\ell-1}}
{\rB(\frac{n+1}{2}, \ell)}
\nonumber\\
& \quad \times
h_{n+\kappa(1,\ell)}(g) 
\tanh [a(\eta; \xi)x-b(\eta, g; \xi) ],
\end{align*}
where
\[
c(n,\ell,\xi)=-\frac{\rB((n+1)/2,\ell)}{\xi^2\Delta_{1,\ell,\xi}}\sqrt{\tbinom{n+\kappa(1,\ell)}{n}}=\frac{\Delta_{1,\ell}}{\xi^2\Delta_{1,\ell,\xi}}c(n,\ell).
\] The same change of variables gives
\[
\|T_{1,\ell,\xi}[h_nw]\|_{L^1(\R^2)}=|c(n,\ell,\xi)|\E[|h_{n+\kappa(1,\ell)}(G)|]\leq |c(n,\ell,\xi)|,
\]
by the orthonormality of the Hermite polynomials and the Cauchy--Schwarz inequality,
where $G\sim\rN(0,\tfrac12)$. Thus the reconstruction integral is absolutely convergent, and $\|h_nw\|_{L^\infty(\R)}\leq |c(n,\ell,\xi)|$.
Take independent random variables $G\sim\rN(0,\tfrac12)$ and $X>0$ with $\tanh^2 X\sim\rBeta(\tfrac{n+1}{2},\ell)$. Using \eqref{eq:eta_kappa2} with $\eta=\tanh^2 X$, we obtain
\begin{align*}
h_n(x)w(x)
&=c(n,\ell,\xi)\E\Bigg[
h_{n+\kappa(1,\ell)}(G)
\tanh\left(\frac{x}{\xi}\sinh X-\frac{G}{\xi}\cosh X\right)\Bigg],
\end{align*}
$x\in\R$, $n\in\N_0$, for any $\ell\in\N$ and $\xi>0$.
Setting $\xi=1$, we obtain the probabilistic representation in terms of $\{G,X\}$ given in Proposition \ref{cor:main_L2} \textup{(i)}. By Proposition \ref{cor:main_L2}, this proves the representation \eqref{eq:main_L2} in Theorem \ref{thm:main_L2}. The result for general $\xi>0$ also proves the corresponding assertion of Proposition \ref{prop:scale}.

%%%%%%%%%%%%%%%%%%%%%%%%%%%%%%%%%
\subsection{
Proof of Proposition \ref{cor:main_S'}}
\label{sec:proof_main_S'_equivalence}

In the Gaussian construction, $U=G_1/G_2$ is standard Cauchy and is independent of $Z=p^{-2}\sum_{j\in J_3}G_j^2\sim\rGamma(\ell,p^2)$, since $J_1,J_2,J_3$ are pairwise disjoint. This gives (i). The change $Y=Z^{-1/2}$ gives (ii) by (D8), and $V=\sqrt{2p^2Z}\sim\chi_{2\ell}$ gives (iii). Substitution in the parameter functions preserves their joint law, including the output parameter, proving the proposition. Denominators are nonzero almost surely.

%%%%%%%%%%%%%%%%%%%%%%%%%%%%%
\subsection{Proof of Theorem \ref{thm:main_S'}}
\label{sec:proof_main_S'}
By Proposition \ref{cor:main_S'}, it suffices to establish the probabilistic representation in terms of the collection $\{Z,U\}$ given in \textup{(i)} of that proposition. Since $\phi_p$ belongs to neither $L^1(\R)$ nor $L^2(\R)$, Theorem \ref{thm:reconstruction} cannot be applied directly. We instead use Lemma \ref{thm:Tell_exact} (ii) with the renormalized activation.
By \eqref{eq:ren_bias}, for any $a>0$,
\begin{equation}
\int_{\R}|\tanh_{\rm ren}(ax;au)|\,du=2|x|.
\label{eq:regularized_bound}
\end{equation}
In particular, this bound is uniform in $a$ and justifies Fubini's
theorem both for the spatial integral and for the expectation below.

For $p\ne0$, the Fourier integral of the derivative of $\tanh$ gives
\[
\int_{\R}\phi_p(u)\frac{a}{\cosh^2(a(t-u))}\,du
=\phi_p(t)\int_{\R}\frac{e^{ipv/a}}{\cosh^2 v}\,dv %\\
=2\phi_p(t)\frac{\pi p/(2a)}{\sinh(\tfrac{\pi p}{2a})}.
\]
Here we used the standard Fourier integral
$\int_{\R} (e^{isv}/\cosh^2 v) \,dv=\pi s/\sinh(\pi s/2)$,
with its continuous value at $s=0$. Indeed, substituting $r=e^{2v}$
gives $2\rB(1+\tfrac{is}{2},1-\tfrac{is}{2})=\pi s/\sinh(\pi s/2)$ by the gamma reflection formula.
Integrating in $t$ from $0$ to $x$, we obtain
\begin{equation}
\int_{\R}\phi_p(u)\tanh_{\rm ren}(ax;au)\,du
=\frac{2}{ip}\frac{\pi p/(2a)}{\sinh(\pi p/(2a))}
\{\phi_p(x)-\phi_p(0)\}.
\label{eq:regularized_fourier}
\end{equation}

In \eqref{eq:T_phi}, retain
$e^{ipb/a}=\sqrt{2\pi}\phi_p(b/a)$ and replace $\tanh(ax-b)$
by $\tanh(ax-b)-\tanh(-b)$. The contributions from $a>0$ and $a<0$
are equal by the oddness of $\tanh$ and the factor ${\rm sgn}(a)$.
On $a>0$, put $z=(2\xi a)^{-2}$ and $u=b/a$. Then
\[
a=\frac{1}{2\xi\sqrt z},\qquad b=\frac{u}{2\xi\sqrt z},
\qquad \left|\frac{\partial(a,b)}{\partial(z,u)}\right|
=\frac{1}{8\xi^2 z^2}.
\]
Including both signs of $a$, the product of the Jacobian and
$(\xi a)^{-2(\ell+1)}$ is $2^{2\ell}z^{\ell-1}/\xi^2$.
Consequently the regularized integral is
\begin{align*}
&\int_{\R^2}T_{1,\ell,\xi}[\phi_p](a,b)
\{\tanh(ax-b)-\tanh(-b)\}\,da\,db\\
&=\frac{ip(-1)^\ell 2^\ell\Gamma(\ell)}
{\xi^2\Delta_{1,\ell,\xi}
\sqrt{2\kappa(1,\ell)!}}\\
&\quad\times\int_0^\infty\frac{p^{2\ell}z^{\ell-1}e^{-p^2z}}
{\Gamma(\ell)}\,dz
\int_{\R}\phi_p(u)\tanh_{\rm ren}\left(\frac{x}{2\xi\sqrt z};\frac{u}{2\xi\sqrt z}\right)\,du.
\end{align*}
The change of variables is justified for the absolute integrand by \eqref{eq:regularized_bound}. The coefficient in this expression is
\[
c(p,\ell,\xi)=\frac{ip(-1)^\ell2^\ell\Gamma(\ell)}{\xi^2\Delta_{1,\ell,\xi}\sqrt{2\kappa(1,\ell)!}}=\frac{\Delta_{1,\ell}}{\xi^2\Delta_{1,\ell,\xi}}c(p,\ell).
\]
Let $Z\sim\rGamma(\ell,p^2)$.
By the gamma density and the substitution $k=2\xi|p|\sqrt z$,
we have $z=k^2/(4\xi^2p^2)$ and
$|p|^{2\ell}z^{\ell-1}dz=k^{2\ell-1}dk/(2^{2\ell-1}\xi^{2\ell})$.
Thus
\[
\E_Z\left[\frac{\pi\xi p\sqrt Z}{\sinh(\pi\xi p\sqrt Z)}\right]
=\frac{|p|^{2\ell}}{\Gamma(\ell)}\int_0^\infty
\frac{\pi\xi |p|\sqrt z}{\sinh(\pi\xi |p|\sqrt z)}z^{\ell-1}e^{-p^2z}\,dz
=\frac{\pi\cI_\xi(2\ell)}{2^{2\ell}\xi^{2\ell}\Gamma(\ell)}.
\]
Substitution of the definition of $\Delta_{1,\ell,\xi}$ gives
\[
c(p,\ell,\xi)\frac{2}{ip}\frac{\pi\cI_\xi(2\ell)}{2^{2\ell}\xi^{2\ell}\Gamma(\ell)}=1.
\]
Thus averaging \eqref{eq:regularized_fourier} yields $\phi_p(x)-\phi_p(0)$ for the regularized integral. Taking $U$ independent of $Z$ with Cauchy density $q$ gives the desired expectation with output parameter $c(p,\ell,\xi)\phi_p(U)/q(U)$. The expectation of the absolute value of the weighted activation is 
$2 |c(p,\ell,\xi)||x|/\sqrt{2\pi}$ by \eqref{eq:regularized_bound}. Setting $\xi=1$, we obtain the probabilistic representation in terms of $\{Z,U\}$ given in Proposition \ref{cor:main_S'} \textup{(i)}. By Proposition \ref{cor:main_S'}, this proves the representation \eqref{eq:main_S'} in Theorem \ref{thm:main_S'}. The result for general $\xi>0$ also proves the corresponding assertion of Proposition \ref{prop:scale}. The case $p=0$ is immediate from the constant term.

%%%%%%%%%%%%%%%%%%%%%%%%%%%%%%%
\subsection{
Proof of Lemma \ref{thm:S}}
\label{sec:proof_S}
%%%%%%%%%%%%%%%%%%%%%%%%%%%%%%%%

Convolution with the one-dimensional heat kernel along $\widehat{\u}$ preserves the Schwartz space. Polynomial weights are bounded by sums of weights in the shifted variable and powers of $s$; Gaussian moments are finite. Differentiation under the integral is justified by the same bounds. Thus \eqref{eq:S2} follows directly from \eqref{eq:S}. 
%%%%%%%%%%%%%%%%%%%%%%%%%%%%%%
\subsection{
Proof of Proposition \ref{thm:T_multi}}
\label{sec:proof_T_multi}
%%%%%%%%%%%%%%%%%%%%%%%%%%%%%%%%
Put
\[
F(u)=\int_{(\R\widehat{\a})^\perp}f(u\widehat{\a}+\y)\,d\y.
\]
Since \(f\) and all its derivatives are rapidly decreasing, differentiation under the integral and integration over the perpendicular coordinates show that \(F\in\mathcal S(\mathbb R)\).
Rodrigues' formula and $\kappa(m,\ell)$ integrations by parts in \eqref{eq:ridgelet1b} give
\begin{align*}
T_{m,\ell,\xi}[f](\a,b)
&=\frac{1}{\Delta_{m,\ell,\xi}
\sqrt{2^{\kappa(m,\ell)}\kappa(m,\ell)!}(\xi a)^{\kappa(m,\ell)}}\\
&\quad\times\int_{\R}F^{(\kappa(m,\ell))}(u)w(\xi(au-b))\,du.
\end{align*}
All boundary terms vanish because \(F\) and all its derivatives are rapidly decreasing. For $t=1/(2\xi a)^2$, the last Gaussian factor is $(\xi a)^{-1}$ times the heat kernel at $b/a-u$. Commuting differentiation and convolution, and using Fubini's theorem in the perpendicular coordinates, gives \eqref{eq:Tell_multi}. At $\a=\bm0$, the original integral equals $\rho_{m,\ell,\xi}(-b)\int f(\x)d\x/\Delta_{m,\ell,\xi}$.

%%%%%%%%%%%%%%%%%%%%%%%%%%%%%%
\subsection{
Proof of Lemma \ref{thm:Tell_exact_m}}
\label{sec:proof_T_exact_m}
%%%%%%%%%%%%%%%%%%%%%%%%%%%%%%%%

By Rodrigues' formula,
\[
h_{\n}(\x)w(\x)=\frac{(-1)^{|\n|}}{\sqrt{2^{|\n|}\n!}}\prod_{j=1}^m\partial_{x_j}^{n_j}w(\x),\qquad \n!=\prod_{j=1}^m n_j!.
\]
Introduce the Gaussian integral
\[
J(\a,b)=\int_{\R^m}w(\x)w(\xi(\a\cdot\x-b))\,d\x
=\frac{1}{\sqrt{1+(\xi a)^2}}w\left(\tfrac{\xi b}{\sqrt{1+(\xi a)^2}}\right).
\]
The second equality follows by rotational invariance and completing the square in the parallel coordinate; it also holds at $a=0$. On the Gaussian kernel, $\partial_{x_j}=-a_j\partial_b$. Applying Rodrigues' formula also to $\rho_{m,\ell,\xi}(\a\cdot\x-b)$, integrating by parts in each $x_j$, and differentiating under the integral give
\[
T_{m,\ell,\xi}[h_{\n}w](\a,b)
=\frac{(-1)^{|\n|}\xi^{-\kappa(m,\ell)}\prod_{j=1}^m a_j^{n_j}}
{\Delta_{m,\ell,\xi}\sqrt{2^{|\n|+\kappa(m,\ell)}\n!\kappa(m,\ell)!}}
\partial_b^{|\n|+\kappa(m,\ell)}J(\a,b).
\]
The integrations by parts and differentiation under the integral are justified by the rapid decay of the Gaussian functions and their derivatives.
Differentiating the explicit expression for \(J(\bm a,b)\) with respect to \(b\) and using Rodrigues' formula once more yields \eqref{eq:T_exact_m}, since $\kappa(m,\ell)$ is odd. This argument does not require $a>0$.

%%%%%%%%%%%%%%%%%%%%%%%%%%%%%%
\subsection{
Proof of Proposition \ref{cor:main_L2_m}}
\label{sec:proof_main_L2_m_equivalence}

In Theorem \ref{thm:main_L2_m} (i), $U^2$ and $V^2$ are independent gamma random variables with unit rate and shapes $(|\n|+m)/2$ and $(\kappa(m,\ell)-m)/2$. The ratio $U^2/(U^2+V^2)$ has the beta law in Proposition \ref{cor:main_L2_m} (i), independently of $G$ and $\bS$, where $\bS$ is uniformly distributed on the unit sphere. Substitution establishes equivalence in law between the collections in Theorem \ref{thm:main_L2_m} (i) and Proposition \ref{cor:main_L2_m} (i).

\begin{description}
\item[\textup{(i)}]
Using the standard gamma and Dirichlet identities \cite{JKB95,KBJ00}, by normalizing a standard Gaussian vector in $\R^m$, we see that
$(S_j^2)_{j=1}^m$ has the Dirichlet distribution with all parameters $1/2$,
and the signs of $S_j$ are independent Rademacher variables, independent of the squares.
Multiplying the density of the squares by $\prod_{j=1}^m (S_j^2)^{n_j/2}$
changes the parameters to $(n_j+1)/2$ and contributes the factor $D(\n)$.
Indeed, for $m\geq2$ the density of the squares is proportional to $\prod_j v_j^{-1/2}$, with constant $\Gamma(m/2)/\Gamma(1/2)^m$. 
After multiplication by $\prod_j v_j^{n_j/2}$, the new normalizing constant is $\Gamma((|\n|+m)/2)/\prod_j\Gamma((n_j+1)/2)$. Their ratio is $D(\n)=\E[\prod_j|S_j|^{n_j}]\leq1$. This is a change of probability measure, not an equality of the original and tilted parameter laws. More precisely, for any bounded measurable function $F$,
\begin{align*}
\E\left[\prod_{j=1}^m S_j^{n_j}F(\bS)\right]
&=D(\n)\E\left[\prod_{j=1}^m\varepsilon_j^{n_j}
F((\varepsilon_j\sqrt{V_j})_{j=1}^m)\right],
\end{align*}
where $\bm V\sim\mathrm{Dirichlet}(\tfrac{n_1+1}{2},\ldots,\tfrac{n_m+1}{2})$ is independent of the signs.
For $m=1$ the simplex consists of the single point $V_1=1$.
Take $X>0$ as in Proposition \ref{cor:main_L2_m} \textup{(i)}, independently of $\bm V$ and the signs. Then setting
$Q_0=1-\tanh^2 X$ and $Q_j=V_j\tanh^2 X$ ($1\leq j\leq m$) gives the Dirichlet law in \textup{(ii)}.
Indeed, independent $Y_0\sim\rGamma(\tfrac{\kappa(m,\ell)-m}{2},1)$ and $Y_j\sim\rGamma(\tfrac{n_j+1}{2},1)$ ($1\leq j\leq m$) yield this law by normalization by their sum; the normalized first $m$ components are independent of their sum.
Apply the angular identity to $F(\bm s)=\tanh(\sinh X\,\bm s\cdot\x-G\cosh X)$ for fixed $G,X$, then average against $c(\n,m,\ell)h_{|\n|+\kappa(m,\ell)}(G)$. Since $\widetilde c(\n,m,\ell)=D(\n)c(\n,m,\ell)$, this proves equivalence in representation between parts (i) and (ii) of Proposition \ref{cor:main_L2_m}, without invoking Theorem \ref{thm:main_L2_m}. Since the angular factors and $\tanh$ are bounded and the normalized Hermite polynomial evaluated at $G$ is square integrable, both weighted activations are integrable.

\item[\textup{(ii)}]
Set $R_j=Q_j/Q_0$. The inverse transformation is
$Q_0=(1+\sum_j R_j)^{-1}$ and $Q_j=R_jQ_0$.
The entries of the Jacobian matrix are
\[
\frac{\partial Q_i}{\partial R_j}
=\frac{\delta_{ij}}{1+\sum_{k=1}^m R_k}
-\frac{R_i}{(1+\sum_{k=1}^m R_k)^2},\qquad 1\leq i,j\leq m.
\]
The matrix determinant lemma gives the absolute Jacobian $(1+\sum_{j=1}^m R_j)^{-m-1}$.
Substitution in the Dirichlet density gives the multivariate beta prime density defined above.
The parameter functions in Proposition \ref{cor:main_L2_m} \textup{(iii)} follow directly from those in Proposition \ref{cor:main_L2_m} \textup{(ii)}.

\item[\textup{(iii)}]
With the independent gamma variables $Y_0,Y_1,\ldots,Y_m$ introduced above, we have $R_j=Y_j/Y_0$.
Since $\sqrt{2Y_0}\sim\chi_{\kappa(m,\ell)-m}$ and $\sqrt{2Y_j}\sim\chi_{n_j+1}$ independently for $1\leq j\leq m$,
we may put $U_j=\sqrt{2Y_j}$ and obtain $R_j=U_j^2/U_0^2$.
Substitution in \textup{(iii)} gives \textup{(iv)}, without changing the output parameter.

\item[\textup{(iv)}]
In Theorem \ref{thm:main_L2_m} (ii), the squared norms $U_j^2$, $0\leq j\leq m$, are independent gamma variables with unit rate and shapes $|J_j|/2$. Hence
\[
\sqrt{2}U_0\sim\chi_{\kappa(m,\ell)-m},\qquad
\sqrt{2}U_j\sim\chi_{n_j+1},\quad 1\leq j\leq m,
\]
independently. The common factor $\sqrt{2}$ cancels in the hidden parameter functions, while the output parameter is unchanged. The signs $\varepsilon_s=\operatorname{sgn}G_{j_s}$ defined in that theorem are independent Rademacher variables, independent of $U_0,U_1,\ldots,U_m$ and $G_1$. Thus the random variables $\sqrt{2}U_0,\ldots,\sqrt{2}U_m$ and these signs, together with $G=G_1$, give the representation in Proposition \ref{cor:main_L2_m} \textup{(iv)}, proving the equivalence in law. Since $\kappa(m,\ell)-m>0$, the event $U_0=0$ has probability zero; the parameter functions may be defined arbitrarily there. These four representations can be coupled by these transformations on a common probability space. The constructions in Theorem \ref{thm:main_L2_m} (i) and (ii) are distinct.
\end{description}
These transformations establish equality in law between the parameter triples in Theorem \ref{thm:main_L2_m} (ii) and those in Proposition \ref{cor:main_L2_m} (ii)--(iv).
This proves Proposition \ref{cor:main_L2_m}.

%%%%%%%%%%%%%%%%%%%%%%%%%%%%
\subsection{Proof of Theorem \ref{thm:main_L2_m}}
\label{sec:proof_main_L2_m}
By Proposition \ref{cor:main_L2_m}, it suffices to establish the probabilistic representation in terms of the collection $\{G,X,\bS\}$ given in \textup{(i)} of that proposition.
Applying the exact result \eqref{eq:T_exact_m}
in Lemma \ref{thm:Tell_exact_m}
to the reconstruction formula
\eqref{eq:reconst_T1},
we have the equality,
\begin{align*}
h_{\n}(\x) w(\x) 
&=
-\frac{1}{\Delta_{m,\ell,\xi}}
\sqrt{
\tbinom{|\n|+\kappa(m,\ell)}{n_1, \cdots, n_m, \kappa(m,\ell)}
}
%\sqrt{\frac{(n+2 \ell+1)!}{n! (2 \ell+1)!}}
\nonumber\\
& \quad
\times 
\int_{\R^m} d \a \int_{\R} db \,
\tanh(\a \cdot \x-b)
\frac{\{(\xi a)^2\}^{|\n|/2}}{(1+(\xi a)^2)^{(|\n|+\kappa(m,\ell)+1)/2}} 
\nonumber\\
& \quad
\times 
h_{|\n|+\kappa(m,\ell)} \left(
\tfrac{\xi b}{\sqrt{1+(\xi a)^2}} \right)
w \left(
\tfrac{\xi b}{\sqrt{1+(\xi a)^2}} \right)
\prod_{j=1}^m \widehat{a}_j^{n_j},
\end{align*}
$\x \in \R^m$, $\n \in \N_0^m$
for any $\ell \in \N$ and $\xi>0$,
where $a=|\a|$ and 
$\widehat{\a}=(\widehat{a}_1, \dots, \widehat{a}_m)
=\a/a$.
We denote the standard surface area measure
on $\S^{m-1}$ as $d \widehat{\a}$, which is
normalized as
$\int_{\S^{m-1}} d \widehat{\a}
=\Omega_{m-1}=2 \pi^{m/2}/\Gamma(m/2)$.
We change the integration variables as
$(\a, b) \in \R^{m+1} 
\to 
(\eta, \widehat{\a}, g) \in [0,1] \times \S^{m-1}  \times \R$ by \eqref{eq:eta_kappa1}
and $\widehat{\a}=\a/|\a|$. Including the radial factor $a^{m-1}$, the Jacobian is
\[
d\a\,db=\frac{\eta^{(m-2)/2}(1-\eta)^{-(m+3)/2}}{2\xi^{m+1}}\,d\eta\,dg\,d\widehat{\a}.
\]
Then the above equality is written as
\begin{align*}
h_{\n}(\x) w (\x)
&= c(\n, m, \ell, \xi) 
\int_{-\infty}^{\infty} d g 
\frac{e^{-g^2}}{\sqrt{\pi}} 
\int_0^1 d \eta \, 
\frac{\eta^{(|\n|+m)/2-1} (1-\eta)^{(\kappa(m,\ell)-m)/2-1}}
{\rB(\frac{|\n|+m}{2}, \frac{\kappa(m,\ell)-m}{2})}
\nonumber\\
& \quad \times \int_{\S^{m-1}} \frac{d \widehat{\a}}{\Omega_{m-1}} \,
h_{|\n|+\kappa(m,\ell)}(g) 
\tanh [a(\eta; \xi) \widehat{\a} \cdot \x
-b(\eta, g; \xi) ] 
\prod_{j=1}^m \widehat{a}_j^{n_j},
\end{align*}
where
\begin{align*}
c(\n,m,\ell,\xi)&=-\frac{\Omega_{m-1}}{2\xi^{m+1}\Delta_{m,\ell,\xi}}\rB\left(\tfrac{|\n|+m}{2},\tfrac{\kappa(m,\ell)-m}{2}\right)\sqrt{\tbinom{|\n|+\kappa(m,\ell)}{n_1,\ldots,n_m,\kappa(m,\ell)}}\\
&=\frac{\Delta_{m,\ell}}{\xi^{m+1}\Delta_{m,\ell,\xi}}c(\n,m,\ell).
\end{align*}
The normalization factor for the representation in Theorem \ref{thm:main_L2_m} (ii) is $D(\n)c(\n,m,\ell,\xi)$, so the same scaling relation holds. Here
$a(\eta; \xi)$ and $b(\eta, g; \xi)$
are given by \eqref{eq:eta_kappa2}. The same change of variables gives
\[
\|T_{m,\ell,\xi}[h_{\n}w]\|_{L^1(\R^{m+1})}\leq |c(\n,m,\ell,\xi)|,
\]
since $|\widehat a_j|\leq1$ and the normalized Hermite polynomials are orthonormal with respect to the Gaussian measure. Thus the reconstruction integral is absolutely convergent. 
Take independent random variables $G\sim\rN(0,\tfrac12)$, $X>0$ with $\tanh^2 X\sim\rBeta(\tfrac{|\n|+m}{2},\tfrac{\kappa(m,\ell)-m}{2})$, and $\bS\sim\rUniform(\S^{m-1})$. Using \eqref{eq:eta_kappa2} with $\eta=\tanh^2 X$, we obtain
\begin{align*}
h_{\n}(\x)w(\x)
&=c(\n,m,\ell,\xi)\E\Bigg[h_{|\n|+\kappa(m,\ell)}(G)\prod_{j=1}^m S_j^{n_j}\\
&\qquad\times\tanh\left(\frac{\sinh X}{\xi}\bS\cdot\x-\frac{G}{\xi}\cosh X\right)\Bigg],
\end{align*}
$\x\in\R^m$, $\n\in\N_0^m$, for any $\ell\in\N$ and $\xi>0$.
This gives the representation in Proposition \ref{cor:main_L2_m} (i) for general $\xi>0$. The equivalences in law are preserved under the same deterministic scaling of the parameter triples. The angular identity established in Section \ref{sec:proof_main_L2_m_equivalence} also applies to the scaled activation function, so the equivalence in representation holds for general $\xi>0$ as well. Setting $\xi=1$, we obtain the probabilistic representation in terms of $\{G,X,\bS\}$ given in Proposition \ref{cor:main_L2_m} \textup{(i)}. By Proposition \ref{cor:main_L2_m}, the equivalence in law yields the construction in Theorem \ref{thm:main_L2_m} \textup{(i)}, while the equivalence in representation yields the construction in Theorem \ref{thm:main_L2_m} \textup{(ii)}. This proves \eqref{eq:main_L2_m}. The result for general $\xi>0$ also proves the corresponding assertion of Proposition \ref{prop:scale}.

%%%%%%%%%%%%%%%%%%%%%%%%%%%
\subsection{Proof of Corollary \ref{cor:chaos_scalar}}
By Theorem \ref{thm:main_L2}, the output parameter is
$c(n,\ell)h_{n+\kappa(1,\ell)}(G_1)$, a scalar multiple of a basis element of
$\mathfrak C_{n+\kappa(1,\ell)}$. Since $\Phi(x)$ is bounded, the asserted
representation follows from the orthogonality of the homogeneous Wiener chaoses.

%%%%%%%%%%%%%%%%%%%%%%%%%%%
\subsection{Proof of Corollary \ref{cor:chaos_fourier}}
We use the complexification of the Gaussian $L^2$ space. In Theorem \ref{thm:main_S'}, 
$\fa=1/(2\sqrt Z)$, where $Z\sim\rGamma(\ell,p^2)$ by Proposition \ref{cor:main_S'} (i). The variable $U=G_1/G_2$ is independent of $\fa$ and has density $q$. For a realization $a>0$ of $\fa$,
\[
\E[|Y|^2\mid \fa=a]=\frac{|c(p,\ell)|^2}{2}
\int_{\R}(1+u^2)|\tanh_{\rm ren}(ax;au)|^2du.
\]
Let $I_x=[\min\{0,x\},\max\{0,x\}]$. By the fundamental
theorem of calculus and the Cauchy--Schwarz inequality,
\[
|\tanh_{\rm ren}(ax;au)|^2
\leq |x|\int_{I_x}a^2\operatorname{sech}^4(a(t-u))dt.
\]
Put $J_j=\int_{\R}s^j\operatorname{sech}^4(s)ds$ for $j=0,2$.
Both are finite. Substituting $s=a(t-u)$ and using oddness
of $s\operatorname{sech}^4(s)$ gives
\begin{align*}
\int_{\R}(1+u^2)|\tanh_{\rm ren}(ax;au)|^2du
&\leq |x|\int_{I_x}\{a(1+t^2)J_0+a^{-1}J_2\}dt\\
&=aJ_0(x^2+x^4/3)+a^{-1}J_2x^2.
\end{align*}
Using the gamma law of $Z$,
\[
\E[\fa]=\frac{|p|\Gamma(\ell-1/2)}{2\Gamma(\ell)},\qquad
\E[\fa^{-1}]=\frac{2\Gamma(\ell+1/2)}{|p|\Gamma(\ell)}.
\]
Both are finite for $\ell\geq1$, proving square integrability.
Simultaneous sign reversal of all Gaussian coordinates leaves $U$ and $Z$
unchanged, hence leaves $Y$ unchanged. By reflection invariance of the Gaussian measure,
\[
\E\Big[Y\prod_j h_{k_j}(G_j)\Big]
=(-1)^{|\bm k|}\E\Big[Y\prod_j h_{k_j}(G_j)\Big].
\]
Thus all odd chaos coefficients vanish. The constant
projection is $\E[Y]=\phi_p(x)-\phi_p(0)$ by Theorem \ref{thm:main_S'}.

%%%%%%%%%%%%%%%%%%%%%%%%%%%
\subsection{Proof of Corollary \ref{cor:chaos_multi}}
%
%\medskip
%\noindent\textit{Proof of Corollary \ref{cor:chaos_multi}.}
In Theorem \ref{thm:main_L2_m} (i), the output parameter is
\[
\fc=c(\n,m,\ell)h_{|\n|+\kappa(m,\ell)}(G_1)\prod_{s=1}^m S_s^{n_s}.
\]
Since the angular factor is bounded and independent of $G_1$, the output parameter is square integrable. With the enumeration of $J_4$ in that theorem, consider the Hermite expansion
\[
\prod_{s=1}^m S_s^{n_s}=\sum_{\bm k\in\N_0^m} A_{\bm k}\prod_{s=1}^m h_{k_s}(G_{j_s}),
\]
with convergence in $L^2$. Reflection of $G_{j_s}$ multiplies the angular factor by $(-1)^{n_s}$ and the corresponding product of Hermite polynomials by $(-1)^{k_s}$. By reflection invariance of the Gaussian measure, $A_{\bm k}$ vanishes unless $k_s\equiv n_s\pmod 2$ for $1\leq s\leq m$.
Consequently, the total Hermite degree of each nonzero term is of the form $\#_{\rm odd}(\n)+2k$, $k\in\N_0$. Multiplication by $h_{|\n|+\kappa(m,\ell)}(G_1)$ adds $|\n|+\kappa(m,\ell)$ to the total degree, since $G_1$ is independent of the Gaussian coordinates in $J_4$.

In Theorem \ref{thm:main_L2_m} (ii), the angular factor is replaced by $\prod_{s=1}^m(\operatorname{sgn}G_{j_s})^{n_s}$,
where $j_s\in J_s$ as specified in that theorem. This factor is bounded, independent of $G_1$, and satisfies the same reflection properties. Hence the output parameter is square integrable and the same restriction on chaos orders follows. If every $n_s$ is even, the sign factor equals one almost surely, so the output parameter belongs to a single homogeneous chaos.

The asserted representation and its absolute convergence follow from the orthogonal decomposition discussed in Section \ref{sec:chaos_selection}, with all other chaos projections of $\fc$ equal to zero.

%%%%%%%%%%%%%%%%%%%%%%%%%%%%%%%%%%%%%
%%%%%%%%%% APPENDICES %%%%%%%%%%
%%%%%%%%%%%%%%%%%%%%%%%%%
\appendix
%%%%%%%%%%%%%%%%%%%%%%%%%%%%%%%%%%%%%%%%%%%
\SSC{Properties of the integral $\cI_\xi(s)$}
\label{app:integral}
\subsection{Basic properties}
\begin{introprop}\label{prop:I_smooth}
For any real $s>0$, $\cI_\xi(s)$ is smooth and strictly increasing in $\xi>0$, with
\[
\frac{\partial}{\partial\xi}\cI_\xi(s)=\frac{\cI_\xi(s+2)}{2\xi^3}.
\]
\end{introprop}
\noindent\textit{Proof.} Differentiation under the integral is justified on compact subintervals of $(0,\infty)$ by integrable bounds on every $\xi$-derivative. Differentiating the Gaussian factor gives the stated derivative, which is positive. \hfill$\square$

The numerical values of $\cI_1(s)$ and exact values of $\cI_\infty(s)$ (see Proposition \ref{prop:Klim}) are shown in Table~\ref{table:bilinear}.
\begin{table}[htbp]
\caption{Numerical values of $\cI_1(s)$ and exact values of $\cI_\infty(s)$ for $s=1,2,\dots,10$.}
\label{table:bilinear}
\centering\small\setlength{\tabcolsep}{3pt}\renewcommand{\arraystretch}{1.8}
\begin{tabular*}{\textwidth}{@{\extracolsep{\fill}}|c||*{5}{c|}} \hline
$s$ & 1 & 2 & 3 & 4 & 5\\ \hline
$\cI_1(s)$ & 0.7263 & 0.5416 & 0.6493 & 1.012 & 1.892\\ \hline
$\cI_\infty(s)$ & $1$ & $\frac{2^{2}\cdot7}{\pi^{3}}\zeta(3)$ & $2$ & $\frac{2^{4}\cdot3\cdot31}{\pi^{5}}\zeta(5)$ & $2^{4}$\\ \hline
\end{tabular*}
\par\smallskip
\begin{tabular*}{\textwidth}{@{\extracolsep{\fill}}|c||*{5}{c|}} \hline
$s$ & 6 & 7 & 8 & 9 & 10\\ \hline
$\cI_1(s)$ & 4.069 & 9.806 & 26.01 & 74.97 & 232.4\\ \hline
$\cI_\infty(s)$ & $\frac{2^{5}\cdot3^{2}\cdot5\cdot127}{\pi^{7}}\zeta(7)$ & $2^{4}\cdot17$ & $\frac{2^{8}\cdot3^{2}\cdot5\cdot7^{2}\cdot73}{\pi^{9}}\zeta(9)$ & $2^{8}\cdot31$ & $\frac{2^{9}\cdot3^{4}\cdot5^{2}\cdot7\cdot23\cdot89}{\pi^{11}}\zeta(11)$\\ \hline
\end{tabular*}
\end{table}

\subsection{Limiting behavior of the normalization factors}
The Riemann zeta function is defined for $\operatorname{Re}s>1$ by
$\zeta(s):=\sum_{k=1}^\infty k^{-s}$.

%%%%%%%%%%%%%%%%%%%%%
\begin{introprop}\label{prop:Klim}
\begin{description}
\item[\textup{(i)}] For $s>0$,
\[
\lim_{\xi\downarrow0}\xi^{-s}\cI_\xi(s)
=\frac{2^s}{\pi}\Gamma(s/2).
\]
\item[\textup{(ii)}] For $s>0$, $0<\cI_\xi(s)<\cI_\infty(s)<\infty$, where
\[
\cI_\infty(s):=\lim_{\xi\to\infty}\cI_\xi(s)
=\frac{2(2^{s+1}-1)\Gamma(s+1)}{\pi^{s+1}}\zeta(s+1).
\]
\item[\textup{(iii)}] The pairing has the limits
\begin{align*}
\lim_{\xi\downarrow0}\xi^{m+1}
\dblpar{\sigma,\rho_{m,\ell,\xi}}_m
&=K_{m,\ell}\frac{2^{\kappa(m,\ell)-m}\Gamma((\kappa(m,\ell)-m)/2)}{\pi},\\
\lim_{\xi\to\infty}\xi^{\kappa(m,\ell)+1}
\dblpar{\sigma,\rho_{m,\ell,\xi}}_m
&=K_{m,\ell}\cI_\infty(\kappa(m,\ell)-m).
\end{align*}
\end{description}
\end{introprop}
\noindent\textit{Proof.}
\begin{description}
\item[\textup{(i)}] With $k=2\xi t$,
\[
\xi^{-s}\cI_\xi(s)=\frac{2^{s+1}}{\pi}
\int_0^\infty t^{s-1}e^{-t^2}
\frac{\pi\xi t}{\sinh(\pi\xi t)}dt.
\]
The last quotient lies in $(0,1]$ and tends to one. Dominated
convergence and the Gamma integral prove the assertion.

\item[\textup{(ii)}] Monotone convergence gives the limiting integral
without the Gaussian factor. For $k>0$,
\[
\frac1{\sinh(\pi k/2)}=2\sum_{j=0}^\infty e^{-\pi(j+1/2)k}.
\]
Tonelli's theorem and the Gamma integral yield
\[
\cI_\infty(s)=\frac{2\Gamma(s+1)}{\pi^{s+1}}
\sum_{j=0}^\infty(j+1/2)^{-s-1} 
=\frac{2\Gamma(s+1)}{\pi^{s+1}}(2^{s+1}-1)\zeta(s+1).
\]
The sum converges for $s>0$. Strict inequality for finite $\xi$
follows from the Gaussian factor.

\item[\textup{(iii)}] Substitute \textup{(i)} and \textup{(ii)} into the pairing
in \eqref{eq:K1}, using the definition of $\kappa(m,\ell)$.
\end{description}
\hfill$\square$

For $s>0$, the integral representation in the proof of (i) also shows that $\xi^{-s}\cI_\xi(s)$ is strictly decreasing in $\xi>0$, since $y/\sinh y$ is strictly decreasing for $y>0$. Its limits are given by (i) and by zero as $\xi\to\infty$, using (ii).

%%%%%%%%%%%%%%%%%%%%%%%%%%%%%%%%%
\SSC{Limiting Representations in $\xi \downarrow 0$
and $\xi \to \infty$}
\label{app:limits}
%%%%%%%%%%%%%%%%%%%%%%%%%
Here we record the limiting forms of the scale-dependent probabilistic representations furnished by Proposition \ref{prop:scale}, using the limits established in Appendix \ref{app:integral}.

%%%%%%%%%%%%%%%%%%%%%%%
\subsection{Univariate Gaussian-weighted Hermite basis}
\label{sec:limits}
%%%%%%%%%%%%%%%%%%%%%%%
Throughout this appendix $\ell$ is fixed. Both endpoints $\xi=0$ and $\xi=\infty$
are understood as limits of representations for $\xi>0$.
Write $f_n(x)=h_n(x)w(x)$ and $f_{\n}(\x)=h_{\n}(\x)w(\x)$
for the single- and multi-component Gaussian-weighted Hermite basis functions, respectively.
All integrals over positive hidden parameters below are iterated integrals, with the
inner expectation or spatial integral evaluated first.
Here $\sgn(a)=1$ for $a>0$, $\sgn(a)=0$ for $a=0$, and $\sgn(a)=-1$ for $a<0$.

\begin{introcor}\label{cor:limit1}
Under the assumptions of Theorem \ref{thm:main_L2}, use the representation in Proposition \ref{cor:main_L2} \textup{(i)} with independent $T\sim\rBeta(\tfrac{n+1}{2},\ell)$ and $G\sim\rN(0,\tfrac12)$.
\begin{description}
\item[\textup{(i)}] As $\xi\downarrow0$, the representation becomes
\[
f_n(x)=c_0\E[h_{n+2\ell+1}(G)\sgn(x\sqrt T-G)],\qquad
c_0=\frac{(-1)^{\ell+1}\sqrt{\frac{(n+2\ell+1)!}{n!}}}{\sqrt2\prod_{j=1}^\ell(n+2j-1)}.
\]

\item[\textup{(ii)}] As $\xi\to\infty$, the representation becomes
\begin{align*}
f_n(x)&=L_{n,\ell}\int_0^\infty a^{-2\ell-1}
\E[h_{n+2\ell+1}(G)\tanh(a(x-G))]da,\\
L_{n,\ell}&=\frac{(-1)^{\ell+1}2^{\ell+1/2}}{\pi\cI_\infty(2\ell)}\sqrt{\frac{(n+2\ell+1)!}{n!}}.
\end{align*}
\end{description}
\end{introcor}
%%%%%%%%%%%%%%%%%%%%%%%%%%%%%%%%
\subsection{Generalized Fourier basis}
\begin{introcor}\label{cor:limit2}
Under the assumptions of Theorem \ref{thm:main_S'}, let $p\ne0$ and use the representation in Proposition \ref{cor:main_S'} \textup{(i)}, where $U\sim{\rm Cauchy}(0,1)$. Put
\[
\sgn_{\rm ren}(z;b)=\sgn(z-b)-\sgn(-b).
\]
\begin{description}
\item[\textup{(i)}] As $\xi\downarrow0$,
\[
\phi_p(x)-\phi_p(0)=\frac{ip}{2}\E\left[\frac{\phi_p(U)}{q(U)}
\sgn_{\rm ren}(x;U)\right] 
=ip\int_0^x\phi_p(u)du.
\]
\item[\textup{(ii)}] As $\xi\to\infty$,
\[
\phi_p(x)-\phi_p(0)=\frac{ip^{2\ell+1}}{\pi\cI_\infty(2\ell)}
\int_0^\infty a^{-2\ell-1}\left\{\int_\R\phi_p(u)\tanh_{\rm ren}(ax;au)du\right\}da.
\]
\end{description}
\end{introcor}
%%%%%%%%%%%%%%%%%%%%%%%%%%%%%%
\subsection{Multivariate Gaussian-weighted Hermite 
basis}
%%%%%%%%%%%%%%%%%%%%%%%%%%%%%
\begin{introcor}\label{cor:limit3}
Under the assumptions of Theorem \ref{thm:main_L2_m}, use the variables in Proposition \ref{cor:main_L2_m} \textup{(ii)}.
\begin{description}
\item[\textup{(i)}] As $\xi\downarrow0$,
\begin{align*}
f_{\n}(\x)&=-\sqrt{\frac{|\n|+\kappa(m,\ell)}{2}}\,C_{\n,m,\ell}
\E\left[h_{|\n|+\kappa(m,\ell)}(G)\prod_{j=1}^m\varepsilon_j^{n_j}
\sgn\left(\sum_{j=1}^m\varepsilon_j\sqrt{Q_j}\,x_j-G\right)\right],\\
C_{\n,m,\ell}&=\frac{(-1)^{(\kappa(m,\ell)-1)/2}}{2^{(\kappa(m,\ell)-1)/2}\pi^{m-1}}
\sqrt{\frac{(|\n|+\kappa(m,\ell)-1)!}{\prod_{j=1}^m n_j!}}
\frac{\prod_{j=1}^m\Gamma((n_j+1)/2)}{\Gamma((|\n|+\kappa(m,\ell))/2)}.
\end{align*}
\item[\textup{(ii)}] As $\xi\to\infty$, using the independent $G$ and $\bS$ in Proposition \ref{cor:main_L2_m} \textup{(i)},
\begin{align*}
f_{\n}(\x)&=L_{\n,m,\ell}\int_0^\infty a^{m-\kappa(m,\ell)-1}
\E\left[h_{|\n|+\kappa(m,\ell)}(G)\prod_{j=1}^m S_j^{n_j}\tanh(a(\bS\cdot\x-G))\right]da,\\
L_{\n,m,\ell}&=\frac{(-1)^{(\kappa(m,\ell)+1)/2}2^{\kappa(m,\ell)/2}\Omega_{m-1}}
{(2\pi)^m\cI_\infty(\kappa(m,\ell)-m)}\sqrt{\frac{(|\n|+\kappa(m,\ell))!}{\prod_{j=1}^m n_j!}}.
\end{align*}
\end{description}
\end{introcor}
%%%%%%%%%%%%%%%%%%%%%%%

For $\xi\to\infty$, the inner expectation or spatial integral is evaluated first, and the limit in the outer integral is justified by Hermite orthogonality or \eqref{eq:regularized_fourier}, respectively.

\bigskip

\noindent\textbf{Acknowledgements}\\
This work was supported by the Japan Society for the Promotion of Science (JSPS) KAKENHI under Grant Numbers JP21H04432, JP22H05105, JP23K25774, and JP24K06888.

\medskip

\noindent\textbf{AI Use Declaration}\\
ChatGPT (OpenAI) was used as an auxiliary tool for exploring and checking mathematical derivations, discussing alternative proof strategies, searching for related literature, refining the English exposition, and preparing the LaTeX manuscript. The authors have carefully verified the mathematical results and reviewed the entire text, and take full responsibility for the content of this manuscript.

%%%%%%%%%%%%%%%%%%%%%%%%%%%%%%%%%%%%%%%

%%%%%%%%%%%%%%%%%%%%%%%%%%%%%%%%%%%%%%%%%%%%%%%%%%%%%%%%%%
\end{document}